%% file: main.tex
\documentclass[10pt,twocolumn,letterpaper]{article}
\input{notation}

\usepackage[pagenumbers]{cvpr}
\input{preamble}
\usepackage{stfloats}
\input{tables/tables}

\title{FAWN: Future-Aligned World-Model Navigation}
\author{Shunmei Dong \quad Kristjan Jurij Tarantelli \quad Simone Ferrari \quad Giorgio Grisetti \quad Luca Di Giammarino\\
Sapienza University of Rome\\
\href{https://rvp-group.github.io/fawn}{\usefont{T1}{zi4}{m}{n}https://rvp-group.github.io/fawn}}

\begin{document}
\raggedbottom
\makeatletter
\twocolumn[{%
  \renewcommand\twocolumn[1][]{#1}%
  \maketitle
  \begin{center}
    \vspace{-1.0em}
    \includegraphics[width=0.95\textwidth]{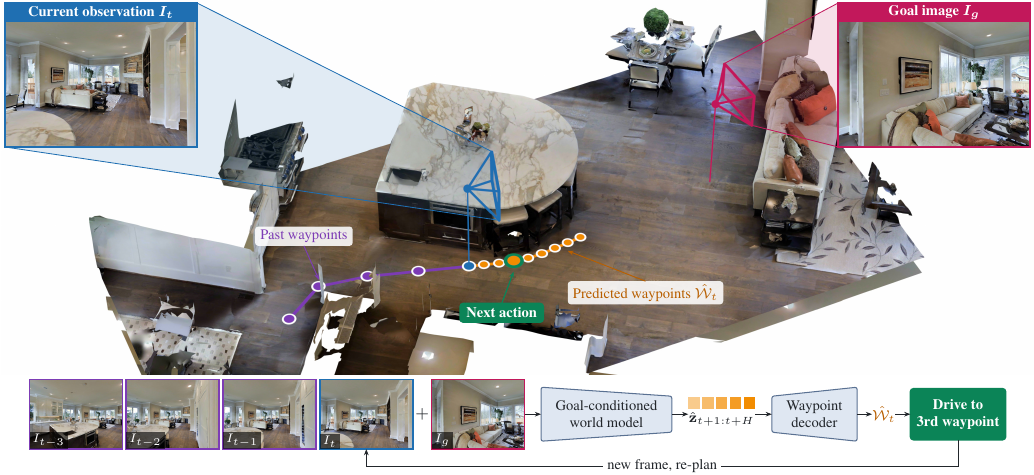}
    \def\@captype{figure}%
    \caption{\textbf{Illustrative example of FAWN.} From recent observations $I_{t-P:t}$ and a goal image $I_g$, FAWN's goal-conditioned world model predicts future latent states $\hat{\bz}_{t+1:t+H}$, which are decoded into waypoints $\hat{\cW}_t$. The robot drives only to the third predicted waypoint, then uses its new observation to re-plan. Purple dots mark past waypoints, the blue dot the current position, orange dots the waypoints predicted at step $t$, and the green ring the next action. Ceilings and near walls are cut away for visualization.}
    \label{fig:navigation_preview}
  \end{center}
  \vspace{0em}
}]
\makeatother
\input{sec/00_abstract}

\input{sec/01_introduction}
\input{sec/02_related_work}
\input{sec/03_method}

\input{sec/04_experiments}

\input{sec/05_conclusion}

{\small
\bibliographystyle{ieeenat_fullname}
\bibliography{main}
}

\input{supplementary/supplementary}

\end{document}

%% file: notation.tex
\usepackage{amsmath}
\usepackage{amssymb}
\usepackage{mathtools}  
\usepackage{etoolbox}   
\usepackage{xspace}

\makeatletter

\newcommand*{\rvp@bold}[1]{\expandafter\newcommand\csname b#1\endcsname{\mathbf{#1}}}
\newcommand*{\rvp@cal}[1]{\expandafter\newcommand\csname c#1\endcsname{\mathcal{#1}}}
\newcommand*{\rvp@bb}[1]{\expandafter\newcommand\csname bb#1\endcsname{\mathbb{#1}}}

\forcsvlist{\rvp@bold}{a,b,c,d,e,g,h,i,j,k,l,m,n,o,p,q,r,s,t,u,v,w,x,y,z}
\forcsvlist{\rvp@bold}{A,B,C,D,E,F,G,H,I,J,K,L,M,N,O,P,Q,R,S,T,U,V,W,X,Y,Z}
\forcsvlist{\rvp@cal}{A,B,C,D,E,F,G,H,I,J,K,L,M,N,O,P,Q,R,S,T,U,V,W,X,Y,Z}
\forcsvlist{\rvp@bb}{A,B,C,D,E,F,G,H,I,J,K,L,M,N,O,P,Q,R,S,T,U,V,W,X,Y,Z}

\newcommand*{\rvp@boldgreek}[1]{%
  \expandafter\newcommand\csname b#1\endcsname{\boldsymbol{\csname #1\endcsname}}}
\forcsvlist{\rvp@boldgreek}{alpha,beta,gamma,delta,epsilon,theta,lambda,mu,nu,xi,pi,rho,sigma,tau,phi,psi,omega}
\forcsvlist{\rvp@boldgreek}{Gamma,Delta,Theta,Lambda,Xi,Pi,Sigma,Phi,Psi,Omega}

\newcommand{\bbSO}{\mathbb{SO}}

\newcommand{\ridx}[2]{{#1}^{(#2)}}    
\newcommand{\range}[3]{{#1}_{#2:#3}}  

\DeclarePairedDelimiter{\norm}{\lVert}{\rVert}

\makeatother

\DeclareMathOperator{\SpatialSoftmax}{SP}
\DeclareMathOperator{\LastState}{Last}
\DeclareMathOperator{\StopGrad}{sg}

%% file: preamble.tex
\usepackage{multirow}
\usepackage{tabularx}
\usepackage{algorithm}
\usepackage[noend]{algpseudocode}
\usepackage{pifont}

\usepackage{colortbl}
\definecolor{bestcell}{HTML}{F7C97F}
\definecolor{secondcell}{HTML}{DCDCDC}
\newcommand{\fs}[1]{\cellcolor{bestcell}\textbf{#1}}
\newcommand{\nd}[1]{\cellcolor{secondcell}\underline{#1}}
\DeclareRobustCommand{\capbest}[1]{{\setlength{\fboxsep}{0.8pt}\colorbox{bestcell}{\textbf{#1}}}}
\DeclareRobustCommand{\capsecond}[1]{{\setlength{\fboxsep}{0.8pt}\colorbox{secondcell}{\underline{#1}}}}

\newif\ifnotes
\notesfalse

\definecolor{cvprblue}{rgb}{0.21,0.49,0.74}
\usepackage[pagebackref,breaklinks,colorlinks,allcolors=cvprblue]{hyperref}
\hypersetup{pdftitle={FAWN: Future-Aligned World-Model Navigation},pdfauthor={Shunmei Dong, Kristjan Jurij Tarantelli, Simone Ferrari, Giorgio Grisetti, Luca Di Giammarino}}
\AtEndPreamble{%
  \crefname{section}{Sec.}{Secs.}%
  \crefname{figure}{Fig.}{Figs.}%
  \crefname{table}{Tab.}{Tabs.}%
  \crefname{equation}{Eq.}{Eqs.}%
  \crefname{algorithm}{Alg.}{Algs.}%
}
\graphicspath{{figures/}}

%% file: tables/tables.tex
\newcommand{\tableInDomain}{%
\begin{table}[!tbp]
    \centering
    \caption{\textbf{Trajectory prediction on SACSoN, RECON, and SCAND.} \emph{Original}: baseline results as reported by NWM~\cite{Bar_2025_CVPR} ($\dagger$, NWM benchmark) and RAE-NWM~\cite{zhang2026rae} ($\ddagger$, RAE-NWM benchmark); FAWN is evaluated on the NWM benchmark, with 6\% of SACSoN windows replaced. \emph{Matched} ($\S$): FAWN, NWM-S, and RAE-NWM evaluated on the same 100 test windows per dataset. Errors are in normalized step units. \capbest{Best} and \capsecond{second-best} results are highlighted within each block; ties share the same marker.
}
    \label{tab:in_domain_trajectory_prediction}
    \footnotesize
    \setlength{\tabcolsep}{2pt}
    \begin{tabular*}{\columnwidth}{@{}cl!{\extracolsep{\fill}}c!{\extracolsep{0pt}}c!{\extracolsep{\fill}}c!{\extracolsep{0pt}}c!{\extracolsep{\fill}}c!{\extracolsep{0pt}}c}
        \toprule
        & \multirow{2}{*}{\textbf{Model}}
        & \multicolumn{2}{c}{\textbf{SACSoN}}
        & \multicolumn{2}{c}{\textbf{RECON}}
        & \multicolumn{2}{c}{\textbf{SCAND}} \\
        \cmidrule{3-4} \cmidrule{5-6} \cmidrule{7-8}
        & & \textbf{ATE}$\downarrow$ & \textbf{RPE}$\downarrow$
        & \textbf{ATE}$\downarrow$ & \textbf{RPE}$\downarrow$
        & \textbf{ATE}$\downarrow$ & \textbf{RPE}$\downarrow$ \\
        \midrule
        \multirow{6}{*}{\rotatebox[origin=c]{90}{\scriptsize\textit{Original}}} & GNM\textsuperscript{\textdagger}~\cite{shah2023gnm} & 3.71 & 1.00 & 1.87 & 0.73 & 2.12 & 0.61 \\
         & NoMaD\textsuperscript{\textdagger}~\cite{sridhar2024nomad} & 3.73 & 0.96 & 1.95 & 0.53 & 2.24 & 0.49 \\
         & NWM\textsuperscript{\textdagger}~\cite{Bar_2025_CVPR} & 4.12 & 0.96 & \nd{1.13} & \nd{0.35} & \nd{1.28} & \nd{0.33} \\
         & DINO-Reg\textsuperscript{\textdaggerdbl}~\cite{zhang2026rae} & 3.14 & 0.75 & 1.46 & 0.36 & 1.44 & \nd{0.33} \\
         & RAE-NWM\textsuperscript{\textdaggerdbl}~\cite{zhang2026rae} & \nd{2.91} & \nd{0.70} & 1.36 & 0.37 & \fs{1.14} & \fs{0.28} \\
         & FAWN\textsuperscript{\textdagger} (Ours) & \fs{1.61} & \fs{0.54} & \fs{1.10} & \fs{0.32} & 2.25 & 0.52 \\
        \midrule
        \multirow{3}{*}{\rotatebox[origin=c]{90}{\scriptsize\textit{Matched}}} & NWM-S\textsuperscript{\textsection}~\cite{Bar_2025_CVPR} & 5.31 & 1.11 & \nd{1.32} & \fs{0.35} & 2.46 & 0.52 \\
         & RAE-NWM\textsuperscript{\textsection}~\cite{zhang2026rae} & \nd{4.16} & \nd{0.94} & 2.04 & 0.50 & \nd{1.08} & \nd{0.28} \\
         & FAWN\textsuperscript{\textsection} (Ours) & \fs{1.38} & \fs{0.47} & \fs{1.27} & \fs{0.35} & \fs{0.75} & \fs{0.23} \\
        \bottomrule
    \end{tabular*}
\end{table}
}

\newcommand{\tableGeneralization}{%
\begin{table}[!tbp]
    \centering
    \caption{\textbf{Zero-shot cross-dataset generalization on EgoWalk. }\capbest{Best} and \capsecond{second-best} results are highlighted.}
    \label{tab:generalization_unseen_environments}
    \footnotesize
    \setlength{\tabcolsep}{9pt}
    \begin{tabular*}{\columnwidth}{@{}l!{\extracolsep{\fill}}c!{\extracolsep{0pt}}ccc}
        \toprule
        \textbf{Method} & \textbf{DTW}$\downarrow$ & \textbf{FDE}$\downarrow$
        & \textbf{ATE}$\downarrow$ & \textbf{RPE}$\downarrow$ \\
        \midrule
        NoMaD~\cite{sridhar2024nomad} & 8.998 & 5.363 & 3.412 & 0.900 \\
        NWM-S~\cite{Bar_2025_CVPR} & \nd{8.436} & \nd{5.050} & \nd{3.210} & \nd{0.826} \\
        RAE-NWM~\cite{zhang2026rae} & 8.844 & 5.222 & 3.323 & 0.852 \\
        FAWN (Ours) & \fs{8.198} & \fs{4.844} & \fs{3.111} & \fs{0.824} \\
        \bottomrule
    \end{tabular*}
\end{table}
}

\newcommand{\tableClosedLoop}{%
\begin{table}[!tbp]
    \centering
    \caption{\textbf{Zero-shot closed-loop navigation on MP3D.} Minimum distance is in meters and end-to-end time in seconds. \capbest{Best} and \capsecond{second-best} results are highlighted. Ties share the same marker.}
    \label{tab:zero_shot_closed_loop_navigation}
    \fontsize{7.5}{9.5}\selectfont
    \setlength{\tabcolsep}{1.5pt}
    \begin{tabular*}{\columnwidth}{@{}l!{\extracolsep{\fill}}c!{\extracolsep{0pt}}cccc}
        \toprule
        \textbf{Method} & \textbf{SR@1m}$\uparrow$ & \textbf{SR@0.2m}$\uparrow$
        & \textbf{Min. Dist.}$\downarrow$ & \textbf{SPL@1m}$\uparrow$ & \textbf{Time}$\downarrow$ \\
        \midrule
        NoMaD~\cite{sridhar2024nomad} & 50.00\% & \nd{19.33\%} & 1.647 & 41.54\% & \nd{0.028} \\
        NWM-S~\cite{Bar_2025_CVPR} & 52.67\% & 12.67\% & \nd{1.541} & 44.31\% & 30.158 \\
        RAE-NWM~\cite{zhang2026rae} & \nd{55.33\%} & \nd{19.33\%} & 1.570 & \nd{46.93\%} & 125.175 \\
        FAWN (Ours) & \fs{66.67\%} & \fs{49.33\%} & \fs{1.141} & \fs{58.50\%} & \fs{0.015} \\
        \bottomrule
    \end{tabular*}
\end{table}
}

\newcommand{\tableAblation}{%
\begin{table*}[t]
    \centering
    \caption{\textbf{Ablation results on trajectory prediction and closed-loop navigation.} Trajectory prediction is evaluated on SACSoN, RECON, and SCAND, while closed-loop navigation is evaluated on MP3D. \capbest{Best} and \capsecond{second-best} results are highlighted.}
    \label{tab:ablation_world_model}
    \begingroup
    \footnotesize
    \setlength{\tabcolsep}{2pt}
    \begin{tabular*}{\textwidth}{@{\extracolsep{\fill}}l*{6}{c}!{\extracolsep{\fill}}c!{\extracolsep{0pt}}c!{\extracolsep{\fill}}c!{\extracolsep{0pt}}c!{\extracolsep{\fill}}c!{\extracolsep{0pt}}c!{\extracolsep{\fill}}c!{\extracolsep{0pt}}c}
        \toprule
        \multirow{2}{*}{\textbf{Variant}}
        & \multirow{2}{*}{\textbf{WM}}
        & \multirow{2}{*}{$\cL_{\mathrm{wm}}$}
        & \multirow{2}{*}{\shortstack{\textbf{AR}\\\textbf{Rollout}}}
        & \multirow{2}{*}{\shortstack{\textbf{Target}\\\textbf{SG}}}
        & \multirow{2}{*}{\shortstack{\textbf{Pool after}\\\textbf{WM}}}
        & \multirow{2}{*}{\textbf{FA Dec.}}
        & \multicolumn{2}{c}{\textbf{SACSoN}}
        & \multicolumn{2}{c}{\textbf{RECON}}
        & \multicolumn{2}{c}{\textbf{SCAND}}
        & \multicolumn{2}{c}{\textbf{Closed-loop on MP3D}} \\
        \cmidrule(lr){8-9}\cmidrule(lr){10-11}\cmidrule(lr){12-13}
        \cmidrule(lr){14-15}
        & & & & & &
        & \textbf{ATE}$\downarrow$ & \textbf{RPE}$\downarrow$
        & \textbf{ATE}$\downarrow$ & \textbf{RPE}$\downarrow$
        & \textbf{ATE}$\downarrow$ & \textbf{RPE}$\downarrow$
        & \textbf{SR@0.2m}$\uparrow$ & \textbf{SPL@0.2m}$\uparrow$ \\
        \midrule
        \textbf{Direct Trajectory}
        & $\times$ & $\times$ & --- & --- & --- & ---
        & 1.751 & 0.553 & 1.407 & 0.388 & 2.601 & 0.551 & 39.33\% & 36.98\% \\
        \addlinespace[2pt]
        \textbf{WM w/o} $\cL_{\mathrm{wm}}$
        & $\checkmark$ & $\times$ & $\checkmark$ & --- & $\checkmark$ & $\checkmark$
        & 1.718 & 0.580 & 1.179 & 0.337 & \nd{2.271} & \fs{0.512} & 40.67\% & 38.10\% \\
        \addlinespace[2pt]
        \textbf{WM w/o AR Rollout}
        & $\checkmark$ & $\checkmark$ & $\times$ & $\checkmark$ & $\checkmark$ & $\checkmark$
        & \nd{1.621} & \fs{0.533} & 1.144 & 0.322 & 2.333 & 0.518 & 38.67\% & 36.35\% \\
        \addlinespace[2pt]
        \textbf{WM w/o Stop-Grad}
        & $\checkmark$ & $\checkmark$ & $\checkmark$ & $\times$ & $\checkmark$ & $\checkmark$
        & 1.716 & 0.589 & 1.835 & 0.519 & 2.370 & 0.533 & \nd{42.00\%} & \nd{39.44\%} \\
        \addlinespace[2pt]
        \textbf{WM w/ Early Pooling}
        & $\checkmark$ & $\checkmark$ & $\checkmark$ & $\checkmark$ & $\times$ & $\checkmark$
        & 1.831 & 0.615 & 1.174 & 0.344 & 2.415 & 0.564 & 32.00\% & 29.69\% \\
        \addlinespace[2pt]
        \textbf{WM w/o FA Dec. (P2P)}
        & $\checkmark$ & $\checkmark$ & $\checkmark$ & $\checkmark$ & $\checkmark$ & $\times$
        & 1.655 & \nd{0.538} & 1.107 & \fs{0.297} & 2.412 & 0.521 & 33.33\% & 30.87\% \\
        \addlinespace[2pt]
        \textbf{WM w/o FA Dec. (sDTW)}
        & $\checkmark$ & $\checkmark$ & $\checkmark$ & $\checkmark$ & $\checkmark$ & $\times$
        & 1.885 & 0.584 & \fs{1.042} & 0.320 & 2.408 & 0.530 & 16.67\% & 15.39\% \\
        \addlinespace[2pt]
        \textbf{FAWN (Full)}
        & $\checkmark$ & $\checkmark$ & $\checkmark$ & $\checkmark$ & $\checkmark$ & $\checkmark$
        & \fs{1.606} & 0.542 & \nd{1.096} & \nd{0.315} & \fs{2.246} & \nd{0.517} & \fs{49.33\%} & \fs{46.20\%} \\
        \bottomrule
    \end{tabular*}
    \endgroup
\end{table*}
}

%% file: sec/00_abstract.tex
\begin{abstract}
Image-goal visual navigation requires predicting navigation trajectories toward visually specified targets while generalizing across diverse environments. Existing navigation world models often rely on future visual generation and candidate trajectory evaluation, introducing substantial computational overhead. In this paper, we propose FAWN (Future-Aligned World-Model Navigation) to directly predict navigation waypoints from future latent visual states. Given a goal image and a history of visual observations, a goal-conditioned transition model and an autoregressive forward model predict future latent representations without explicit action inputs or RGB reconstruction. A future-aligned decoder then maps each future latent state to its corresponding waypoint, directly connecting visual dynamics prediction with navigation trajectory generation. The framework is jointly trained using waypoint supervision and latent future prediction objectives. 
FAWN achieves competitive or superior performance across diverse benchmarks, generalizing effectively to the unseen EgoWalk dataset. In zero-shot closed-loop navigation on Habitat MP3D, it raises success rates at the 1~m and 0.2~m thresholds by about 11 and 30 percentage points over the strongest world-model baseline, RAE-NWM, while running $\sim$8,300$\times$ faster. 

\end{abstract}

%% file: sec/01_introduction.tex
\section{Introduction}
\label{sec:introduction}

Visual navigation is a fundamental capability for autonomous robots operating in unfamiliar environments. In image-goal navigation, a robot aims to reach a target location specified by an RGB goal image, relying on visual observations without access to a pre-built map~\cite{shah2021ving,shah2021rapid,shah2023gnm,Chen_2026_CVPR}. However, partial observations, occlusions, and viewpoint changes make it challenging to infer the surrounding spatial structure and determine feasible motions toward the goal.

End-to-end learning-based approaches have emerged as effective solutions for goal-conditioned visual navigation~\cite{shah2023gnm,shah2023vint,sridhar2024nomad,Ren_2026_CVPR}. However, reactive policies that directly map observations to actions rely heavily on instantaneous perception and therefore lack predictive reasoning and local dynamics understanding~\cite{yang2026wamnav}. In contrast, navigation world models, such as NWM~\cite{Bar_2025_CVPR} and RAE-NWM~\cite{zhang2026rae}, typically adopt a modularly decoupled approach, in which action-conditioned future visual predictions are used to simulate and evaluate candidate trajectories for navigation planning. However, such planning-based approaches require repeated model rollouts and candidate evaluation at inference time, introducing substantial computational overhead. More recently, world-action models, such as WAM-Nav~\cite{yang2026wamnav} and SWAM~\cite{chen2026swam}, have sought to integrate future visual prediction and action generation within unified diffusion-based frameworks, reducing the reliance on separate planning procedures. Nevertheless, such unified generative formulations can involve substantial model capacity and complex training procedures. We therefore investigate whether a compact latent-space model can leverage predicted future visual states to directly guide navigation trajectory generation, as shown in Fig.~\ref{fig:navigation_preview}.

To this end, we propose FAWN (Future-Aligned World-Model Navigation), a world-model-guided approach to image-goal navigation. FAWN combines the direct trajectory generation of reactive policies with the explicit future prediction of navigation world models, without relying on candidate trajectory evaluation or joint visual-action generation. Inspired by prior studies on modeling visual dynamics through latent representations and future-state prediction~{\expandafter\def\csname NAT@sort\endcsname{0}\cite{edwards2019ilpo,cui2024dynamo,goswami2025osviwm}}, we develop a goal-conditioned autoregressive latent world model that predicts future visual representations from recent observations and a goal image. Rather than treating these predictions as intermediate observations for evaluating alternative navigation plans, we use the resulting latent trajectory to directly generate a sequence of local waypoints. In this way, future visual prediction becomes an integral part of trajectory generation, without requiring RGB reconstruction or iterative test-time planning.

We evaluate FAWN across diverse navigation settings, including trajectory prediction on SACSoN~\cite{hirose2023sacson}, RECON~\cite{shah2021rapid}, and SCAND~\cite{karnan2022scand}, zero-shot cross-dataset generalization on EgoWalk~\cite{akhtyamov2025egowalk}, and zero-shot closed-loop navigation on MP3D~\cite{chang2017matterport3d}. Our results demonstrate competitive navigation performance across these evaluations, while achieving the lowest inference latency among the compared methods in closed-loop navigation.

Our contributions are as follows. (1) We develop an efficient world-model-guided framework for image-goal navigation that autoregressively predicts goal-conditioned future visual states in a compact latent space. By directly leveraging these predictions for waypoint generation, FAWN avoids costly RGB reconstruction, candidate trajectory search, and test-time optimization, enabling low-latency navigation inference. (2) We introduce a future-aligned waypoint decoding mechanism that combines spatial feature aggregation with temporal alignment of predicted latent states, thereby effectively translating future visual dynamics into accurate multi-step navigation trajectories. (3) By combining goal-conditioned future visual dynamics learning with explicit latent-state supervision and future-aligned waypoint decoding, FAWN encourages predictive representations that support navigation beyond the training environments. Evaluations on unseen EgoWalk data and zero-shot closed-loop navigation in MP3D demonstrate its cross-dataset generalization and navigation capabilities without additional fine-tuning.

%% file: sec/02_related_work.tex
\section{Related Work}

\begin{figure*}[t]
    \centering
    \includegraphics[width=\textwidth]{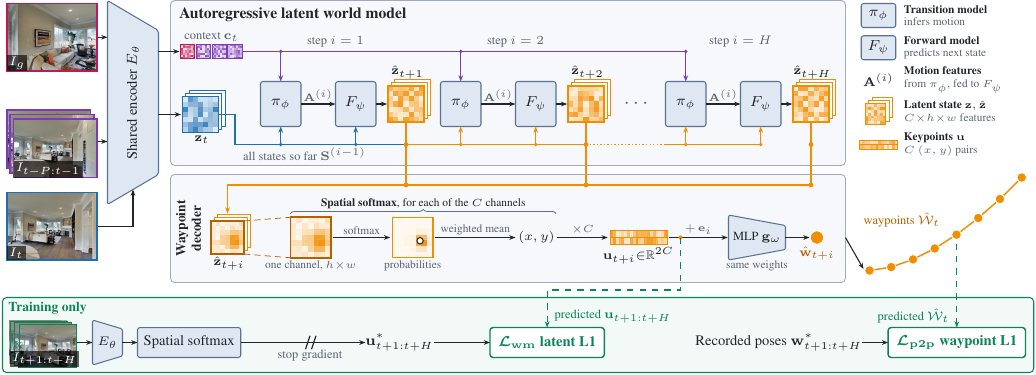}
    \caption{\textbf{Overview of the FAWN framework.} A shared encoder $E_\theta$ maps the goal, past, and current images to latent feature maps of size $C\times h\times w$, with $C=512$ and $h=w=7$. The world model then rolls forward in time: at each step $i$, the transition model $\pi_\phi$ infers motion features from the context $\bc_t$ and all states so far, and the forward model $F_\psi$ predicts the next latent state $\hat{\bz}_{t+i}$, which is appended to the sequence. Each predicted state is decoded into its own waypoint through spatial softmax, temporal encoding, and a shared MLP. During training, encoded future frames provide stop-gradient targets for $\cL_{\mathrm{wm}}$, and recorded poses supervise the waypoints through $\cL_{\mathrm{p2p}}$. The latent world-model backbone is based on OSVI-WM~\cite{goswami2025osviwm}.}
    \label{fig:overview}
\end{figure*}
\label{sec:related-work}

Goal-conditioned visual navigation aims to guide robots toward visually specified goals using egocentric observations~\cite{zhu2017target,li2024memonav,shah2021ving,shah2021rapid}. Classical approaches typically rely on geometric mapping, localization, and explicit planning~\cite{chaplot2020neuraltopologicalslam}, whereas learning-based methods predict navigation actions or trajectories directly from visual observations. Representative approaches such as GNM and related models~\cite{shah2023gnm,shah2023vint} learn transferable navigation policies from diverse robot datasets. However, their point-estimate trajectory predictions are limited in representing multimodal navigation behaviors. NoMaD~\cite{sridhar2024nomad} addresses this limitation through diffusion-based action generation, enabling the modeling of multiple feasible trajectories. Despite these advances, such policies do not explicitly predict future visual states along navigation trajectories.

World models learn predictive representations of environment dynamics to support planning and decision-making~\cite{ha2018world,hafner2019planet,hafner2020dreamer}. Their effectiveness has also been demonstrated in physical robot learning, including visual navigation~\cite{wu2023daydreamer}. In visual navigation, representative approaches such as NWM~\cite{Bar_2025_CVPR} employ action-conditioned video prediction to simulate and evaluate candidate navigation trajectories. RAE-NWM~\cite{zhang2026rae} further models future visual states in a dense representation space, improving geometric consistency and action controllability. Nevertheless, these planning-based approaches rely on repeated world-model predictions and candidate trajectory evaluation, which can incur substantial computational overhead.

To reduce reliance on separate planning procedures, recent studies have explored integrating visual foresight with navigation action generation. WAM-Nav~\cite{yang2026wamnav} employs asymmetric joint diffusion to predict long-horizon navigation actions alongside short-horizon latent visual states, while SWAM~\cite{chen2026swam} jointly generates intermediate RGB-D observations and corresponding action trajectories. Although these approaches demonstrate the potential of unified world-action modeling, their joint generative formulations can require substantial model capacity and complex training procedures. In contrast, FAWN autoregressively predicts goal-conditioned latent visual states and directly maps them to temporally aligned waypoints through a shared lightweight decoder.

%% file: sec/03_method.tex
\section{World-Model-Guided Waypoint Prediction}
\label{sec:method}

\subsection{Formulation}

We consider goal-conditioned visual navigation, where a robot aims to reach a target location specified by an RGB goal image. At each time step $t$, the robot receives a sequence of RGB observations $I_{t-P:t}$, consisting of the current frame and $P$ past frames, along with a goal image $I_g$.
Given these inputs, our objective is to predict a sequence of $H$ future waypoints in the robot's local coordinate frame:
\begin{equation}
\begin{aligned}
\hat{\cW}_t
&= f_\Theta(I_{t-P:t}, I_g) \\
&= \left\{
\hat{\bw}_{t+i}^{(t)}
\right\}_{i=1}^{H}.
\end{aligned}
\end{equation}
where $H$ denotes the future waypoint prediction horizon and $\Theta$ denotes the parameters of the overall navigation model. Each waypoint $\hat{\bw}_{t+i}^{(t)} \in \bbR^2$ represents the predicted position at future time step $t+i$, expressed relative to the robot's current pose. The goal image specifies the navigation target, while the predicted waypoints describe the robot's goal-conditioned local trajectory.

FAWN adopts a latent world-modeling approach to generate navigation trajectories from predicted future visual states. As illustrated in Fig.~\ref{fig:overview}, a shared visual encoder extracts features from the goal image and observation history. A latent transition module and an autoregressive forward model then predict a sequence of future visual representations. Instead of reconstructing future RGB images, our model operates directly in the latent space and maps the predicted future states to temporally aligned waypoints.

The model is trained using both trajectory supervision and latent future prediction supervision. Future RGB observations provide targets for learning visual dynamics, while recorded robot poses supervise waypoint prediction. During inference, only the current and historical RGB observations and the goal image are required to generate the future waypoint sequence.

\subsection{Goal-Conditioned Latent Future Prediction}

\begin{figure}[!tbp]
    \centering
    \includegraphics[width=\columnwidth]{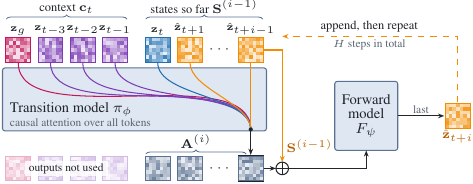}
    \caption{\textbf{Autoregressive Latent Rollout.} One step of the autoregressive rollout in Eq.~\eqref{eq:latent_rollout}. The transition model processes the context and the states so far jointly, and only its outputs at state positions are kept as $\ridx{\bA}{i}$. The forward model receives them concatenated with the states, and its last output is appended as the next state.}
    \label{fig:latent_rollout}
\end{figure}

Given the goal image and visual observations defined above, we first employ a shared ResNet-18~\cite{He_2016_CVPR} encoder to extract spatial visual features. Let $E_\theta$ denote the encoder, which maps each RGB observation $I_k \in \mathbb{R}^{224\times224\times3}$ into a latent state $\bz_k=E_\theta(I_k)\in\bbR^{C\times h\times w}$, where $C=512$ and $h=w=7$. The goal-conditioned context is constructed as $\bc_t=[\bz_g,\bz_{t-P},\ldots,\bz_{t-1}]$, together with the current visual state $\bz_t$. In our implementation, we use three past observations ($P=3$) and predict eight future latent states ($H=8$), corresponding to eight future waypoints.

Building upon the action-model and world-model architecture of OSVI-WM~\cite{goswami2025osviwm}, we adapt this two-module design to image-goal navigation as a latent transition model and a forward model. Specifically, a latent transition model $\pi_\phi$, implemented using causal non-local attention layers~\cite{Wang_2018_CVPR}, infers implicit motion-related features from the goal-conditioned context and the evolving visual states. These layers process the context and the states jointly as one sequence: each spatial location attends to all locations at its own and earlier time steps, so the goal and past observations inform every state position. Unlike action-conditioned world models, our transition model does not require explicit robot actions as input. These inferred transitions, together with the corresponding visual states, are passed to a causal Transformer-based~\cite{Vaswani2017Attention} forward model $F_\psi$ to predict the next latent state.

The autoregressive latent prediction process is illustrated in Fig.~\ref{fig:latent_rollout}. At each prediction step $i$, let $\ridx{\bS}{i-1}=[\bz_t,\hat{\bz}_{t+1},\ldots,\hat{\bz}_{t+i-1}]$ denote the available state sequence, initialized with $\ridx{\bS}{0}=[\bz_t]$. The autoregressive prediction is formulated as
\begin{equation}
\begin{aligned}
\ridx{\bA}{i}
&= \pi_\phi([\bc_t;\ridx{\bS}{i-1}])_{\mathrm{rollout}},\\
\hat{\bz}_{t+i}
&= \LastState\left(
F_\psi(\ridx{\bA}{i}\oplus\ridx{\bS}{i-1})
\right),
\end{aligned}
\label{eq:latent_rollout}
\end{equation}
where $[\cdot;\cdot]$ denotes temporal concatenation, $\oplus$ denotes feature-wise concatenation, and the rollout subscript keeps only the output features at the state positions, since the context serves as input to the attention but its own output features are not passed on. Each predicted state is appended to the sequence and used in subsequent predictions. Repeating this process for $H$ steps produces the future latent trajectory $\range{\hat{\bZ}}{t+1}{t+H}$, which is subsequently used for waypoint prediction without reconstructing future RGB images.

\subsection{Future-Aligned Waypoint Prediction}

The autoregressive world model produces a sequence of future latent visual states, each corresponding to a specific future time step. To translate these predicted states into navigation trajectories, we introduce a temporally aligned waypoint prediction module that establishes a direct mapping between each future visual state and its corresponding waypoint. The bottom of Fig.~\ref{fig:overview} illustrates this decoding process.

Specifically, we apply spatial softmax pooling~\cite{levine2016end} to each predicted latent feature map: for each of the $C$ channels, a softmax over the $h\times w$ locations yields a probability map whose expected coordinates summarize that channel as a single 2D keypoint, giving a compact visual representation $\bu_{t+i}\in\bbR^{2C}$. We then incorporate sinusoidal temporal positional encoding to provide temporal information for each representation. Finally, a shared multilayer perceptron (MLP) maps these representations to two-dimensional waypoints in the robot's local coordinate frame:
\begin{equation}
\begin{aligned}
\bu_{t+i}
&= \SpatialSoftmax(\hat{\bz}_{t+i}),\\
\hat{\bw}_{t+i}^{(t)}
&= \bg_\omega(\bu_{t+i}+\be_i),
\quad i=1,\ldots,H.
\end{aligned}
\label{eq:waypoint_prediction}
\end{equation}
where $\SpatialSoftmax$ denotes spatial softmax pooling, $\be_i$ represents the temporal positional encoding, and $\bg_\omega$ is the shared waypoint decoder. Each predicted waypoint represents the robot's two-dimensional position at the corresponding future time step, relative to its current pose. Through this step-wise mapping, the model transforms the predicted future visual states into a navigation trajectory with explicit temporal correspondence.

\begin{figure*}[t]
    \centering
    \includegraphics[width=\textwidth]{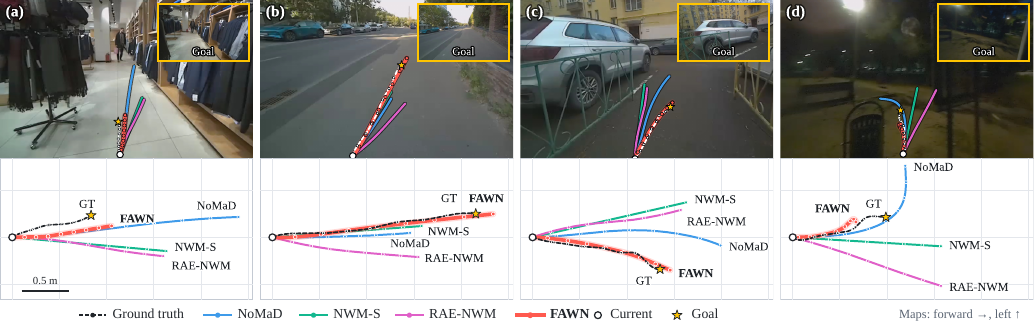}
    \caption{\textbf{Zero-Shot Trajectory Prediction on EgoWalk.} Four examples (a)--(d), each showing the current observation with the goal image inset and predicted trajectories projected onto the ground (top), and the same trajectories in a metric bird's-eye view at a shared scale (bottom). We compare NoMaD, NWM-S, RAE-NWM, and our method against the ground truth. Dots mark waypoints; curves are smoothed for display and ground projections are approximate.}
    \label{fig:egowalk_trajectory}
\end{figure*}

\subsection{Training Objectives}

We train our model with supervision derived from recorded robot trajectories containing synchronized RGB observations and robot poses. For each training sample at time step $t$, a future image from the same trajectory is selected as the navigation goal. The waypoint and visual prediction targets are constructed from the corresponding observations and poses at time steps $t+1,\ldots,t+H$, with $H=8$.

Let $\bp_k\in\bbR^{2}$ denote the recorded robot position at time step $k$, and $\bR_t\in\bbSO(2)$ the robot orientation at time $t$. Following the dataset-specific waypoint normalization used in NoMaD~\cite{sridhar2024nomad}, we transform each future position into the current robot coordinate frame and normalize it by the reference waypoint spacing $s_d$ of dataset $d$:
\begin{equation}
\bw_{t+i}^{*(t)}
=
\frac{\bR_t^\top(\bp_{t+i}-\bp_t)}{s_d},
\quad i=1,\ldots,H.
\label{eq:waypoint_normalization}
\end{equation}
The resulting waypoints provide supervision for the corresponding predicted positions. We employ a point-to-point L1 loss:
\begin{equation}
\cL_{\mathrm{p2p}}
=
\frac{1}{2H}
\sum_{i=1}^{H}
\norm*{
\hat{\bw}_{t+i}^{(t)}
-
\bw_{t+i}^{*(t)}
}_1.
\label{eq:p2p_loss}
\end{equation}

To supervise the predicted visual dynamics, we encode the recorded future RGB observations $I_{t+1:t+H}$ using the shared visual encoder and apply spatial softmax pooling to obtain the target latent representations. Using the pooled predicted states $\bu_{t+i}$ defined in Sec.~3.3, the latent prediction loss is
\begin{equation}
\begin{aligned}
\bu_{t+i}^{*}
&=
\StopGrad\left(
\SpatialSoftmax(E_\theta(I_{t+i}))
\right),\\
\cL_{\mathrm{wm}}
&=
\frac{1}{2CH}
\sum_{i=1}^{H}
\norm*{
\bu_{t+i}
-
\bu_{t+i}^{*}
}_1,
\end{aligned}
\label{eq:latent_loss}
\end{equation}
where $\StopGrad(\cdot)$ denotes the stop-gradient operation. The overall training objective is
\begin{equation}
\cL
=
\cL_{\mathrm{p2p}}
+
\lambda_{\mathrm{wm}}\cL_{\mathrm{wm}},
\label{eq:training_objective}
\end{equation}
where $\lambda_{\mathrm{wm}}$ controls the contribution of latent future prediction supervision.

%% file: sec/04_experiments.tex
\section{Experiments}
\label{sec:experiments}

We evaluate FAWN in terms of trajectory prediction accuracy, zero-shot generalization, and closed-loop navigation efficiency. Experiments on SACSoN, RECON, SCAND, EgoWalk, and Habitat MP3D assess its performance across diverse navigation settings. Ablation studies further validate the contributions of latent future prediction, temporal alignment, and key architectural components. Additional results are provided in the Supplementary Material.

\subsection{Experimental Setup}

\noindent\textbf{Datasets.} We evaluate our approach on three real-world robot navigation datasets: SACSoN/HuRoN~\cite{hirose2023sacson}, RECON~\cite{shah2021rapid}, and SCAND~\cite{karnan2022scand}. SACSoN/HuRoN captures dynamic indoor human-robot interactions, RECON provides unstructured open-world navigation data, and SCAND contains socially compliant navigation demonstrations. We train a single model on the combined training splits and evaluate it on held-out trajectories from each dataset. Following NoMaD~\cite{sridhar2024nomad}, we convert robot poses into relative waypoints in the current robot coordinate frame and normalize them by dataset-specific average step lengths. This ensures a consistent waypoint scale across different robot platforms and datasets.

For zero-shot generalization, we additionally evaluate on EgoWalk~\cite{akhtyamov2025egowalk}, which contains egocentric human walking trajectories collected across diverse indoor and outdoor environments. We further use Matterport3D (MP3D)~\cite{chang2017matterport3d} with the Habitat~\cite{savva2019habitat} simulator for zero-shot closed-loop navigation. Neither EgoWalk nor MP3D is used for training or fine-tuning.

\noindent\textbf{Evaluation Metrics.} We evaluate predicted trajectories using Absolute Trajectory Error (ATE) and Relative Pose Error (RPE)~\cite{sturm12iros_ws}. For zero-shot evaluation on EgoWalk, we additionally report Dynamic Time Warping (DTW)~\cite{sakoe1978dynamic}, Final Displacement Error (FDE)~\cite{windecker2026navitrace}, and model latency per prediction~\cite{han2026devgru}. All trajectory errors are computed in dataset-specific normalized step units. For closed-loop navigation in Habitat, we report Success Rate (SR) at 1.0~m and 0.2~m, Success weighted by Path Length (SPL)~\cite{anderson2018evaluation} at 1.0~m and 0.2~m, minimum distance to the goal over an episode (Min. Dist.)~\cite{Chattopadhyay_2021_ICCV}, and end-to-end inference time per planning step~\cite{Bar_2025_CVPR}. Habitat distances are measured in meters, and inference times in seconds.

\noindent\textbf{Baselines.} We compare FAWN against several representative visual navigation methods. GNM~\cite{shah2023gnm} is a goal-conditioned navigation policy that directly predicts trajectories, while NoMaD~\cite{sridhar2024nomad} employs a diffusion policy for visual navigation and exploration. NWM~\cite{Bar_2025_CVPR} is an action-conditioned video generation model. Due to GPU memory constraints, we use NWM-S (49M) for our own evaluations. RAE-NWM~\cite{zhang2026rae} models navigation dynamics in dense DINOv2 representations. DINO-Reg~\cite{zhang2026rae} is its deterministic variant, which replaces flow matching with direct regression of future DINO tokens. For zero-shot evaluation, we compare against NoMaD, NWM-S, and RAE-NWM on EgoWalk, and NoMaD, NWM-S, and RAE-NWM in Habitat. WAM-Nav~\cite{yang2026wamnav} and SWAM~\cite{chen2026swam} are not included in the quantitative comparisons because their official implementations were unavailable at the time of submission.

\begin{figure}[!tbp]
    \centering
    \includegraphics[width=0.965\columnwidth]{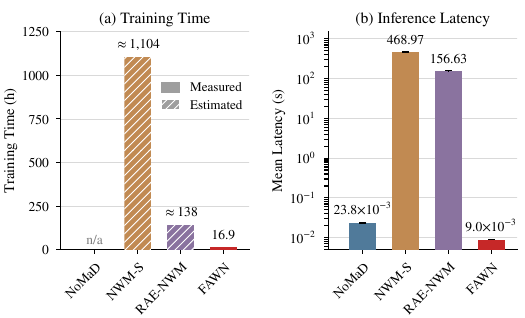}
    \caption{\textbf{Training time and inference latency.} (a) Total training time
on a single RTX 4090: measured for FAWN, and estimated for
NWM-S and RAE-NWM from their original training scale and
measured throughput; NoMaD’s training scale is unavailable. (b) Mean inference latency of the evaluated methods on EgoWalk, with error bars of one standard deviation over
100 samples, on a logarithmic scale.}
    \label{fig:training_inference}
\end{figure}

\noindent\textbf{Implementation Details.} We use a shared ResNet-18 visual encoder for $224\times224$ RGB images. The model takes $P=3$ past observations together with the current frame and predicts $H=8$ future waypoints. Training goals are sampled 4--19 frames ahead, with equal numbers of valid anchors sampled from each dataset without replacement. We train the model for 20 epochs using AdamW with a learning rate of $2.5\times10^{-5}$ and a batch size of 32, saving a checkpoint at the end of each epoch. We set the world-model loss weight to $\lambda_{\mathrm{wm}}=1.0$. Sensitivity to the learning rate and $\lambda_{\mathrm{wm}}$ is analyzed in Sec.~F of the supplementary material. We select the best checkpoint based on validation performance across SACSoN, RECON, and SCAND, and use it for all subsequent evaluations. All training and evaluation experiments were conducted on a workstation equipped with a single NVIDIA GeForce RTX 4090 GPU (24~GB).  Fig.~\ref{fig:training_inference}(a) compares training cost on a single RTX 4090: training FAWN's full model for 20 epochs takes approximately 17 hours, whereas NWM-S and RAE-NWM would need an estimated 1,100 and 140 hours at their original training scale.

\tableInDomain

\subsection{Trajectory Prediction Accuracy}

Following the trajectory evaluation protocol of NWM~\cite{Bar_2025_CVPR}, we train a single model on the combined training splits of SACSoN, RECON, and SCAND, and evaluate it on held-out test trajectories. Each evaluation sample consists of four consecutive RGB observations and a goal image at time step $t+8$. The model predicts eight future waypoints, which are compared with ground-truth trajectories derived from recorded robot poses using ATE and RPE, averaged across evaluation windows.

For FAWN in the original NWM benchmark (†), we use NWM's evaluation indices on RECON and SCAND, with 6\% of SACSoN windows replaced due to data incompatibilities (see Supplementary Material). For the matched evaluation ($\S$), we randomly select 100 test windows per dataset from the common test set shared by FAWN, NWM-S, and RAE-NWM.

As shown in Table~\ref{tab:in_domain_trajectory_prediction}, FAWN achieves the lowest ATE and RPE on SACSoN and RECON in the original benchmark.
We further analyze the SCAND results of the original benchmark in Sec.~B of the Supplementary Material. In the matched evaluation, FAWN achieves the lowest ATE across all three datasets and the lowest or tied-lowest RPE.

\subsection{Zero-Shot Cross-Dataset Generalization}

To evaluate both zero-shot cross-dataset generalization and inference efficiency, we directly test FAWN trained on SACSoN, RECON, and SCAND on EgoWalk~\cite{akhtyamov2025egowalk}, which is unseen by all evaluated methods during training. We use the publicly released pretrained checkpoints for all baselines, without fine-tuning. Following a unified NWM-style trajectory evaluation protocol, all methods are evaluated on the same 100 fixed EgoWalk windows, using four RGB observations and a goal image eight steps ahead. We report DTW, FDE, ATE, RPE, and model latency. To accommodate GPU memory constraints, NWM-S and RAE-NWM process candidate rollouts in smaller batches. Further evaluation details are provided in the Supplementary Material.

As shown in Table~\ref{tab:generalization_unseen_environments}, FAWN achieves the lowest DTW, FDE, ATE, and RPE among all evaluated methods. As shown in Fig.~\ref{fig:egowalk_trajectory}, its predicted trajectories closely follow the ground truth across the four examples, showing better alignment than the baseline methods.

 Fig.~\ref{fig:training_inference}(b) highlights that FAWN achieves substantially lower model latency than NWM-S and RAE-NWM, both of which require explicit planning.

\tableGeneralization
\tableClosedLoop

\subsection{Zero-Shot Simulation in Habitat}

To evaluate zero-shot closed-loop navigation, we test FAWN in Habitat on 150 episodes from Matterport3D (MP3D), without any training or fine-tuning on the simulation environments. Following NRNS~\cite{NEURIPS2021_e02a35b1}, we categorize episodes into three difficulty levels based on geodesic distance: easy ($1.5$--$3\,\mathrm{m}$), medium ($3$--$5\,\mathrm{m}$), and hard ($5$--$10\,\mathrm{m}$), with 50 episodes per level. The benchmark includes 105 near-straight and 45 turning routes. All methods are evaluated on identical episodes with fixed goal images. During navigation, each model predicts future waypoints from recent RGB observations and the goal image, which are used to guide robot actions through repeated replanning. Each episode allows up to 40 replanning steps. We report navigation success, path efficiency, minimum distance to the goal, and end-to-end inference time per planning step. Further implementation details, including our route classification criteria, are provided in Sec.~D of the Supplementary Material.

\begin{figure}[!tbp]
    \centering
    \includegraphics[width=\columnwidth]{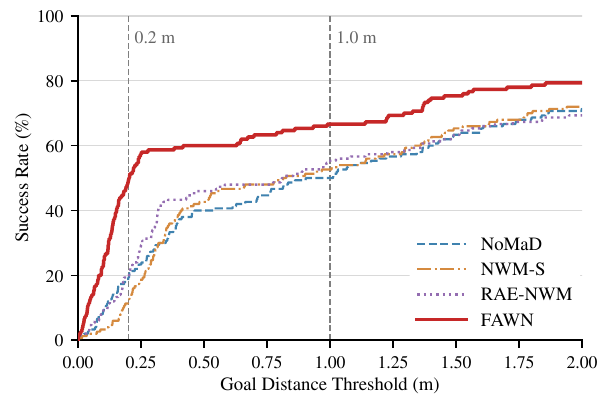}
    \caption{\textbf{Navigation success across goal-distance thresholds on MP3D.} Success rates of different methods over 150 episodes as a function of the goal-distance threshold.}
    \label{fig:mp3d_success_threshold}
\end{figure}

\begin{figure}[!tbp]
    \centering
    \includegraphics[width=\columnwidth]{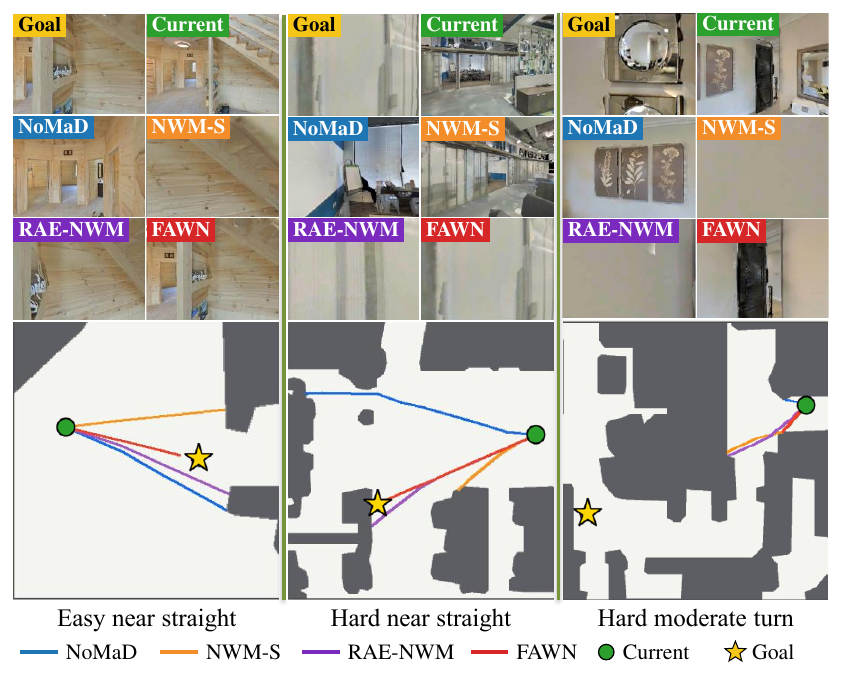}
    \caption{\textbf{Zero-shot closed-loop navigation on MP3D.} Navigation examples across three scenarios of varying difficulty. The top panels show the goal image, initial RGB observation, and final RGB observations captured after each method's navigation execution. The bottom panels compare their executed trajectories on top-down maps.}
    \label{fig:mp3d_closed_loop}
\end{figure}

As shown in Table~\ref{tab:zero_shot_closed_loop_navigation}, FAWN achieves the highest $\mathrm{SR}@1\mathrm{m}$ and $\mathrm{SR}@0.2\mathrm{m}$ among all evaluated methods. It also obtains the highest $\mathrm{SPL}@1\mathrm{m}$ and the lowest minimum distance to the goal. Moreover, FAWN requires only $0.015$~s per planning step, achieving the fastest inference among all evaluated methods. Fig.~\ref{fig:mp3d_success_threshold} further shows that FAWN maintains higher success rates across different goal-distance thresholds, particularly under stricter success criteria. Fig.~\ref{fig:mp3d_closed_loop} illustrates the closed-loop navigation behavior of different methods across three representative MP3D episodes. While FAWN demonstrates effective navigation in some scenarios, challenging environments remain difficult and reveal limitations shared by the evaluated methods.

\subsection{Ablation Studies}

\tableAblation

To investigate the contributions of our key design choices, we conduct seven ablation studies focusing on world-model-guided prediction, future-state supervision, and architectural design. All variants use the same training data and optimization settings, with a fixed prediction horizon of eight waypoints. 
We evaluate their trajectory prediction accuracy on SACSoN, RECON, and SCAND using the original benchmark ($\dagger$), and their closed-loop navigation performance on MP3D.

\noindent\textbf{Goal-Conditioned Navigation with Latent Future Prediction.} Unlike OSVI-WM~\cite{goswami2025osviwm}, which uses expert demonstrations for one-shot visual imitation, FAWN employs goal-conditioned latent future prediction for image-goal navigation. To evaluate its effectiveness in navigation, Direct Trajectory removes the latent world model and directly predicts eight waypoints from goal-conditioned visual features. We further examine the underlying predictive components: WM w/o $\cL_{\mathrm{wm}}$ removes future-state supervision, WM w/o AR Rollout replaces autoregressive prediction with eight learned future queries, and WM w/o Stop-Grad removes gradient detachment from future latent targets. WM w/ Early Pooling applies spatial softmax before the world model instead of after latent prediction. These variants assess the contributions of latent future modeling and its key components within the goal-conditioned navigation framework.

\noindent\textbf{Future-Aligned Waypoint Decoding.} We investigate the importance of preserving temporal correspondence between predicted future latent states and navigation waypoints. WM w/o FA Dec. (P2P) aggregates the predicted future latent states into a global representation and jointly predicts all eight waypoints using point-to-point L1 supervision. Similarly, WM w/o FA Dec. (sDTW) employs global feature aggregation followed by OSVI-WM-style grouped waypoint prediction with Soft-DTW supervision. Both variants retain the same goal-conditioned latent world model, isolating the effect of future-aligned decoding.

\noindent\textbf{Ablation Results.} As shown in Table~\ref{tab:ablation_world_model}, removing future-state supervision, autoregressive rollout, or stop-gradient, as well as applying early spatial pooling, degrades closed-loop navigation performance, demonstrating the effectiveness of latent future prediction in goal-conditioned navigation. Both global P2P and grouped Soft-DTW variants exhibit substantially lower closed-loop success rates, demonstrating the effectiveness of future-aligned waypoint decoding. Although some variants achieve better results on individual offline metrics, the full model demonstrates the strongest overall closed-loop navigation performance.

%% file: sec/05_conclusion.tex
\section{Conclusion}

In this paper, we presented Future-Aligned World-Model Navigation (FAWN), a world-model-guided framework for image-goal navigation. FAWN combines goal-conditioned latent future prediction with future-aligned waypoint decoding: (1) a transition model based on causal attention infers motion, (2) an autoregressive world model predicts future latent states, and (3) a waypoint decoder aligns each future latent state with its corresponding waypoint. This way, FAWN avoids the computational overhead of reconstructing RGB images and evaluating candidate trajectories, and directly outputs the waypoints to follow. Experimental results demonstrate FAWN's strong performance and its ability to generalize to unseen environments, achieving the highest success rates among the compared methods in zero-shot closed-loop navigation while running orders of magnitude faster than planning-based world models.

FAWN also has limitations. It does not explicitly model global route structure or incorporate explicit exploration, and it replans at fixed waypoint intervals. These factors may limit navigation success in challenging scenarios, particularly when the goal is outside the robot's current field of view or sharp turns are required. Moreover, closed-loop evaluation is limited to simulation.

Future work will explore integrating global planning for longer-range navigation, incorporating obstacle avoidance and adaptive waypoint selection, extending the framework to goal-free exploration, and validating its performance on physical robots.

%% file: supplementary/supplementary.tex
\def\suppdir{supplementary/}
\clearpage
\setcounter{figure}{0}
\setcounter{table}{0}
\renewcommand{\theHfigure}{S\arabic{figure}}
\renewcommand{\theHtable}{S\arabic{table}}
\renewcommand{\topfraction}{0.9}
\renewcommand{\dbltopfraction}{0.9}
\renewcommand{\textfraction}{0.07}
\renewcommand{\floatpagefraction}{0.8}
\renewcommand{\dblfloatpagefraction}{0.8}
\setcounter{topnumber}{3}
\setcounter{dbltopnumber}{3}
\setcounter{totalnumber}{4}
\renewcommand{\thefigure}{S\arabic{figure}}
\maketitlesupplementary
\setcounter{section}{0}
\appendix
\input{\suppdir sections/A}

\input{\suppdir sections/B}

\input{\suppdir sections/C}
\input{\suppdir sections/D}
\input{\suppdir sections/E}
\input{\suppdir sections/F}

%% file: supplementary/sections/A.tex
\section{Additional Implementation Details}
\noindent\textbf{Network Architecture.} Our framework employs a shared ResNet-18 visual encoder to process four consecutive observations and a goal image, producing spatial feature maps of size $512\times7\times7$ from $224\times224$ RGB inputs. The encoder is initialized from scratch using Kaiming initialization and trained end-to-end. The goal-conditioned latent transition module consists of six causal non-local layers, each with four attention heads and a total Q/K/V projection dimension of 128, while preserving 512 feature channels. The forward model employs a single causal Transformer layer with four attention heads, a hidden dimension of 512, and a feed-forward dimension of 2048. It uses learnable positional embeddings and an embedding dropout rate of 0.3. Together, these modules autoregressively predict eight future latent states.

\noindent\textbf{Future-Aligned Waypoint Decoder.} Each predicted future latent state is processed by spatial softmax pooling, yielding a 1024-dimensional representation. Sinusoidal temporal positional encoding is added with a dropout rate of 0.1. A shared MLP with dimensions $1024\rightarrow256\rightarrow2$, ReLU activation, and hidden-layer dropout of 0.2 maps each representation to its corresponding two-dimensional waypoint. The decoder parameters are shared across all eight prediction steps.

\noindent\textbf{Training Configuration.} We train a single model on the combined training splits of SACSoN, RECON, and SCAND. The model is optimized using AdamW with the training configurations summarized in Table~\ref{tab:supp_training_configurations}.

\input{\suppdir tables/table_s1}

%% file: supplementary/tables/table_s1.tex
\begin{table}[htbp]
  \centering
  \renewcommand{\thetable}{S\arabic{table}}
  \caption{Training configurations of our framework.}
  \label{tab:supp_training_configurations}
  \small
  \setlength{\tabcolsep}{4pt}
  \begin{tabular}{@{}ll@{}}
    \toprule
    Configuration & Value \\
    \midrule
    Optimizer & AdamW \\
    Training epochs & 20 \\
    Batch size & 32 \\
    Peak learning rate & $2.5\times10^{-5}$ \\
    Learning-rate scheduler & OneCycleLR \\
    Weight decay & $1\times10^{-3}$ \\
    World-model loss weight ($\lambda_{\mathrm{wm}}$) & 1.0 \\
    Numerical precision & BF16 mixed precision \\
    Random seed & 17 \\
    \bottomrule
  \end{tabular}
\end{table}

%% file: supplementary/sections/B.tex
\section{Trajectory Prediction Accuracy}
\label{sec:supp_in_domain}
\noindent\textbf{Dataset Preparation and Sampling.} Training samples are constructed from valid trajectory anchors containing four consecutive observations and eight future supervision frames. For each anchor at time \(t\), a goal image is uniformly sampled from the interval \([t+4,\min(t+19,T-1)]\), while waypoint and latent-state supervision always correspond to frames \(t+1\) through \(t+8\). We employ dataset-balanced anchor sampling, drawing 77,181 valid anchors without replacement from each dataset per epoch, resulting in 231,543 training samples. RGB images are resized to \(224\times224\) and normalized using ImageNet statistics.

\noindent\textbf{Dataset-specific Waypoint Normalization.} Table~\ref{tab:supp_waypoint_normalization} summarizes training and test split trajectory counts and dataset-specific waypoint normalization factors. The SCAND training count excludes duplicate aliases.

\input{\suppdir tables/table_s2}

\begin{figure*}[t]
  \centering
  \includegraphics[width=\linewidth]{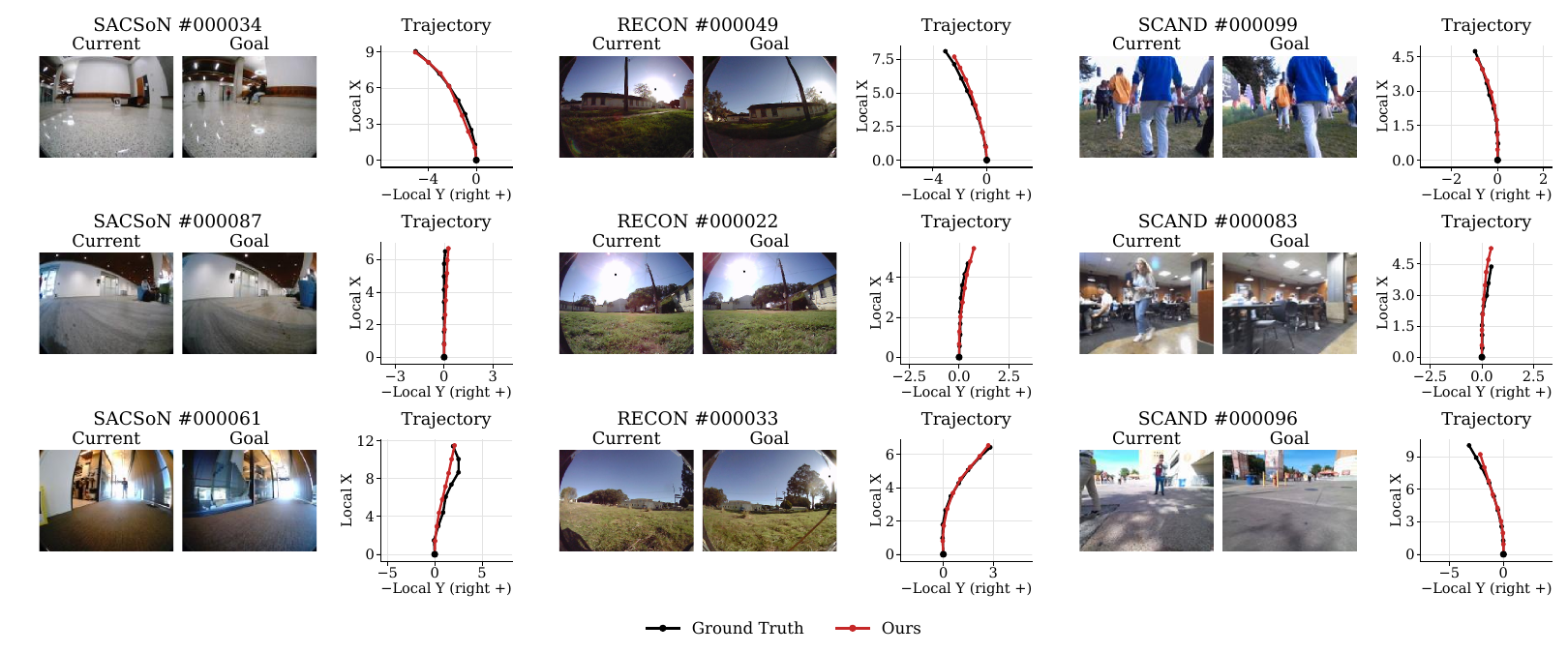}
  \captionsetup{skip=5pt}
  \caption{\textbf{Qualitative trajectory prediction examples on SACSoN, RECON, and SCAND under the original benchmark (\(\dagger\)).} Predicted waypoints from our method are compared with ground-truth trajectories across representative navigation scenarios.}
  \label{fig:supp_in_domain_trajectory_examples}
\end{figure*}

\begin{figure*}[t]
  \centering
  \includegraphics[width=\linewidth]{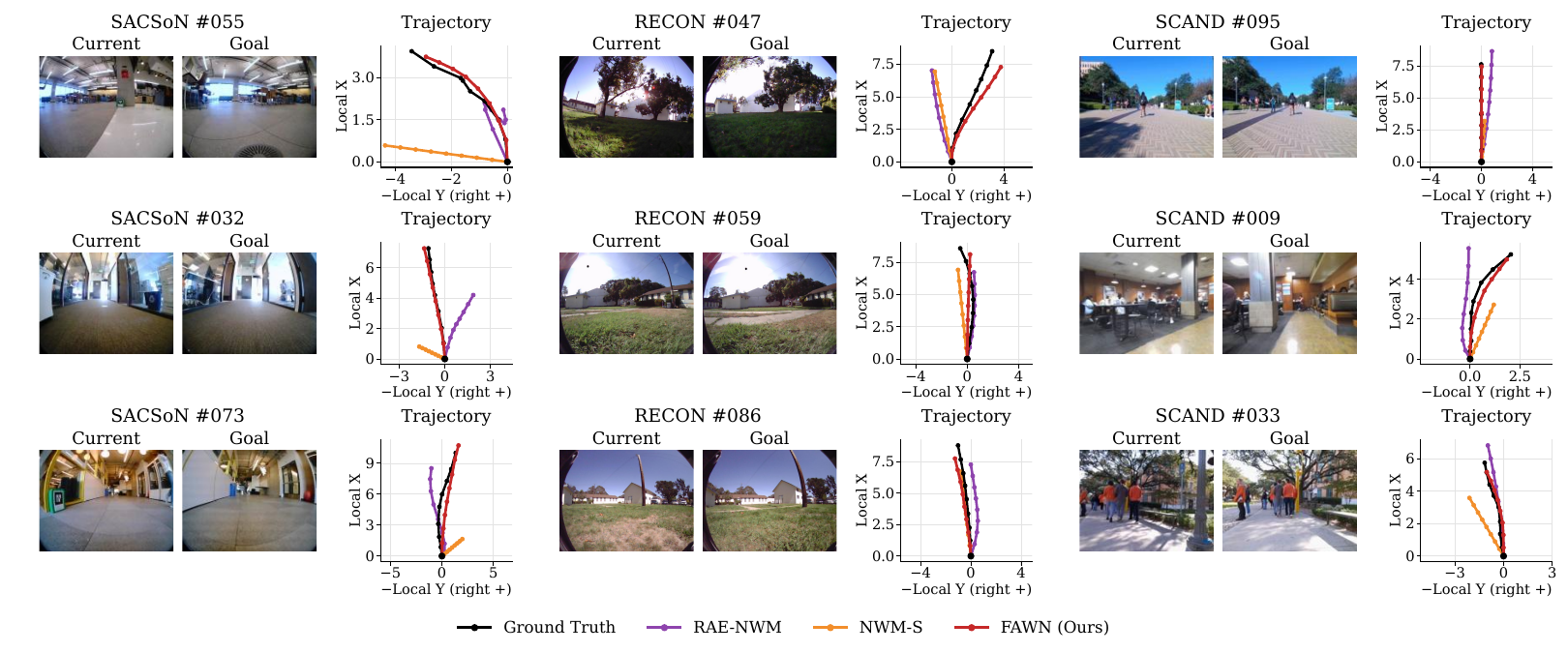}
  \captionsetup{skip=5pt}
  \caption{\textbf{Qualitative trajectory comparison on SACSoN, RECON, and SCAND under the matched evaluation (\(\S\)).} Each example shows the current observation, goal image, and trajectories predicted by FAWN, RAE-NWM, and NWM-S against the ground truth, evaluated on identical test windows.}
  \label{fig:supp_matched_eval_qualitative}
\end{figure*}

\noindent\textbf{Offline Evaluation and SACSoN Index Adaptation.} For the original benchmark (\(\dagger\)), we adopt 100 fixed evaluation entries per dataset. The original NWM evaluation indices are retained for RECON and SCAND. For SACSoN, since a small number of trajectories referenced by NWM are unavailable in the processed dataset, we adapt the reference indices while preserving the evaluation size and maximizing reuse of the original indices.

Specifically, 26 train/test trajectory pairs are exchanged to align the reference trajectories with the held-out split while maintaining disjoint training and testing trajectories. Among the original 100 indexed entries, 77 are retained unchanged, 17 are adjusted to the latest valid earlier anchor within the same trajectory, and the remaining six are replaced using deterministic sampling with seed 17. A valid anchor \(c\) must satisfy \(c\geq3\) and \(c+8<T\), with all required observations, poses, and future frames available. Replacement anchors are sampled without replacement from the remaining valid test candidates.

\noindent\textbf{Matched Evaluation Window Sampling.} In addition to the original benchmark, we construct a matched evaluation set (\(\S\)) by randomly selecting 100 test windows per dataset from the common held-out test data shared by FAWN, NWM-S, and RAE-NWM, using a fixed seed of 17. Each window contains four consecutive observations, a goal image at \(t+8\), and eight future waypoints. All three methods are evaluated on identical windows using the same ATE/RPE computation and dataset-specific normalization.

\noindent\textbf{Validation and Checkpoint Selection.} Checkpoint selection is performed using a separate fixed validation set containing 100 randomly sampled windows from each of SACSoN, RECON, and SCAND. Validation trajectories are disjoint from both training and formal evaluation trajectories. We select the checkpoint by minimizing the average of dataset-wise normalized ATE and RPE across the three datasets, using fixed reference values for each metric. The selected checkpoint is subsequently used for the reported evaluations.

\subsection{SCAND Evaluation Analysis}

FAWN has higher ATE and RPE than some baselines on the original SCAND benchmark, motivating a check of the evaluation protocol and test-window composition. We use the same checkpoint as in the main paper. All 100 entries match NWM's fixed indices in \texttt{navigation\_eval.pkl} and belong to its test split. We ensure that the trajectory identifiers, current and goal frames, observation histories, future ground-truth trajectories, coordinate transformations, and ATE/RPE computation are fully consistent with the original NWM evaluation protocol. To assess sensitivity to window selection, we sampled eight mutually disjoint sets of 100 windows from the same 15 test trajectories used by the original NWM benchmark (Table~\ref{tab:supp_scand_sampling}), without reusing its evaluation windows.

The original benchmark yields an ATE/RPE of 2.246/0.517, compared with a mean of 1.001/0.297 across the eight random test subsets, with standard deviations of 0.108/0.026. The original benchmark has higher errors than each random subset.

\input{\suppdir tables/table_s3}

SCAND uses a dataset-specific StepNorm factor of \(0.38\,\mathrm{m}\), giving a reference distance of \(8\times0.38=3.04\,\mathrm{m}\) for the eight-step horizon. The original benchmark has a shorter mean path than the random sample (1.499 vs.\ 3.028\,m) and larger cumulative yaw changes (Table~\ref{tab:supp_scand_characteristics}). Both samples cover the same 15 test trajectories, with different time windows and sampling weights. The mismatch between the normalization reference scale and the shorter paths with larger turns may contribute to the higher errors, but StepNorm was held fixed throughout the comparison.

\input{\suppdir tables/table_s4}

%% file: supplementary/tables/table_s2.tex
\begin{table}[htbp]
  \centering
  \renewcommand{\thetable}{S\arabic{table}}
  \caption{Dataset statistics and waypoint normalization factors.}
  \label{tab:supp_waypoint_normalization}
  \small
  \setlength{\tabcolsep}{3pt}
  \begin{tabular}{@{}ccccc@{}}
    \toprule
    Dataset & Train Traj. & Test Traj. & Eval. Samples & Spacing (\(s_d\)) \\
    \midrule
    RECON & 9,468 & 2,367 & 100 & 0.250~m \\
    SACSoN & 2,364 & 591 & 100 & 0.255~m \\
    SCAND & 483 & 121 & 100 & 0.380~m \\
    \bottomrule
  \end{tabular}
\end{table}

%% file: supplementary/tables/table_s3.tex
\begin{table}[htbp]
  \centering
  \renewcommand{\thetable}{S\arabic{table}}
  \caption{\textbf{SCAND trajectory prediction across different evaluation subsets.} The original NWM-indexed benchmark and eight mutually disjoint random subsets use the same 15 test trajectories, with 100 evaluation windows per subset. The random subsets exclude the original benchmark windows. ATE and RPE are reported in dataset-normalized step units.}
  \label{tab:supp_scand_sampling}
  \small
  \setlength{\tabcolsep}{4pt}
  \begin{tabular}{@{}lrrr@{}}
    \toprule
    Group & \(N\) & ATE\(\downarrow\) & RPE\(\downarrow\) \\
    \midrule
    Original Benchmark & 100 & 2.246 & 0.517 \\
    \midrule
    Random 01          & 100 & 1.150 & 0.329 \\
    Random 02          & 100 & 1.070 & 0.319 \\
    Random 03          & 100 & 1.001 & 0.300 \\
    Random 04          & 100 & 0.871 & 0.274 \\
    Random 05          & 100 & 1.105 & 0.320 \\
    Random 06          & 100 & 0.951 & 0.294 \\
    Random 07          & 100 & 1.013 & 0.288 \\
    Random 08          & 100 & 0.847 & 0.253 \\
    \bottomrule
  \end{tabular}
\end{table}

%% file: supplementary/tables/table_s4.tex
\begin{table}[htbp]
  \centering
  \renewcommand{\thetable}{S\arabic{table}}
  \caption{\textbf{Motion characteristics of the original and randomly sampled SCAND test subsets.} Both samples cover the same 15 trajectories. The original benchmark has shorter paths and larger cumulative heading changes. Random N800 reports ATE/RPE as means across the eight random subsets.}
  \label{tab:supp_scand_characteristics}
  \small
  \setlength{\tabcolsep}{4pt}
  \begin{tabular}{@{}lrr@{}}
    \toprule
    Characteristic & \shortstack{Original\\N100} & \shortstack{Random\\N800} \\
    \midrule
    Spot windows (\%)                     & 82.00 & 55.00 \\
    Thompson trajectory (\%)             & 38.00 & 16.38 \\
    Mean goal distance (m)                & 1.465 & 3.017 \\
    Mean 8-step path length (m)           & 1.499 & 3.028 \\
    Mean cumulative yaw change (\(^{\circ}\)) & 15.88 & 9.42 \\
    ATE\(\downarrow\)                     & 2.246 & 1.001 \\
    RPE\(\downarrow\)                     & 0.517 & 0.297 \\
    \bottomrule
  \end{tabular}
\end{table}

%% file: supplementary/sections/C.tex
\section{Zero-Shot Cross-Dataset Generalization}
\begin{figure*}[!t]
  \centering
  \includegraphics[width=\textwidth]{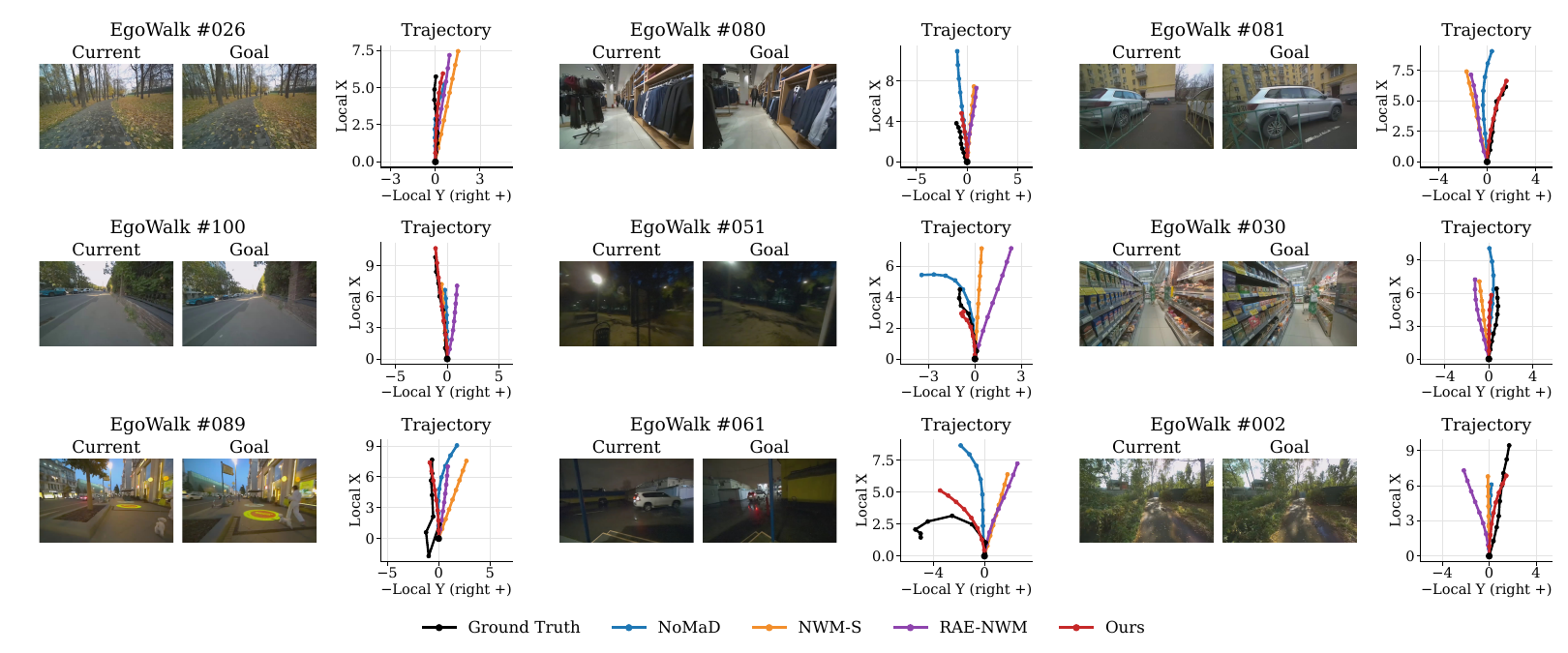}
  \captionsetup{skip=5pt}
  \caption{\textbf{Qualitative trajectory prediction examples on EgoWalk.} Each example shows the current observation, goal image, and trajectories predicted by FAWN, NoMaD, NWM-S, and RAE-NWM, together with the ground truth.}
  \label{fig:supp_egowalk_qualitative}
\end{figure*}

\noindent\textbf{EgoWalk Evaluation.} For zero-shot cross-dataset evaluation, we construct a fixed N100 benchmark of 100 windows covering 95 EgoWalk trajectories. Following the dataset-specific waypoint normalization adopted by NoMaD and NWM, we compute the EgoWalk normalization factor as the mean Euclidean displacement between consecutive ground-truth robot positions over the eight future steps of all 100 evaluation windows (800 transitions in total), yielding 0.2193\,m per step, which is shared by all methods. The benchmark includes 28 straight, 24 left-turning, 24 right-turning, and 24 high-curvature examples. The evaluation windows were selected based on motion-type coverage and trajectory diversity and fixed before running any model evaluations, without considering model performance. Each window uses four observations, a goal image at \(t+8\), and eight future waypoint targets. Figure~\ref{fig:supp_egowalk_qualitative} presents nine qualitative examples on EgoWalk, comparing the trajectories predicted by FAWN, NoMaD, NWM-S, and RAE-NWM against the ground truth.

\begin{figure*}[!t]
  \centering
  \includegraphics[width=\linewidth]{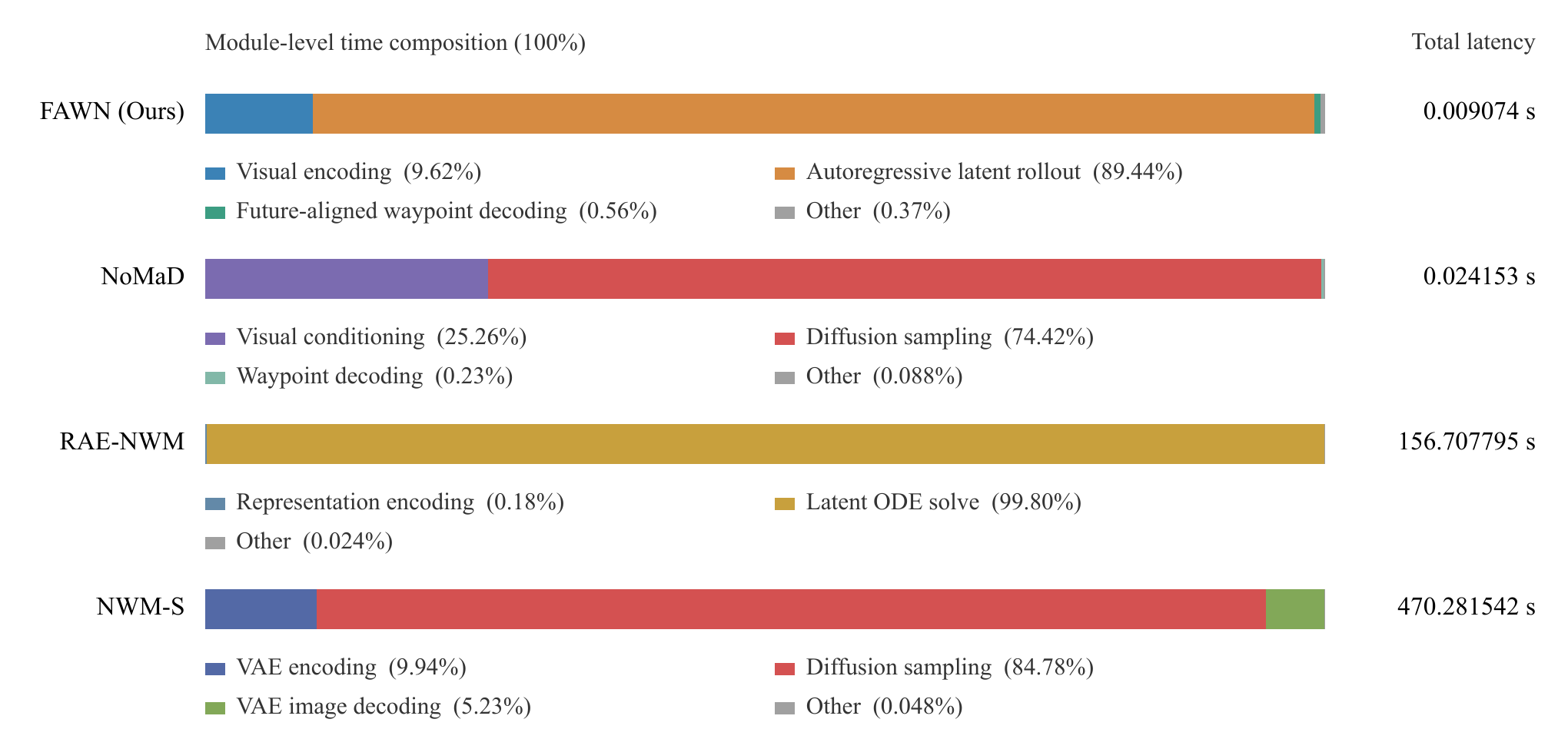}
  \captionsetup{skip=5pt}
  \caption{Inference-time composition and total latency on EgoWalk.}
  \label{fig:supp_egowalk_inference_time_composition}
\end{figure*}

\input{\suppdir tables/table_s5}

\noindent\textbf{Inference-Time and Computational Cost Analysis.} To further analyze computational efficiency, we examine the inference-time composition of NoMaD, NWM-S, RAE-NWM, and our method on EgoWalk. The methods employ different inference pipelines: NoMaD generates trajectories through diffusion-based sampling, while NWM-S and RAE-NWM rely on world-model predictions and candidate trajectory evaluation for planning. In contrast, our method directly generates waypoints through autoregressive latent prediction and future-aligned decoding. For the module-level timing analysis, all methods are evaluated on the same EgoWalk window on a single NVIDIA GeForce RTX 4090 GPU. NoMaD and FAWN are profiled after 20 warm-up predictions, while NWM-S and RAE-NWM are profiled after one warm-up prediction. These single-window measurements are reported separately from the N100 average inference latencies in the main paper, as module-level instrumentation may introduce minor timing variations.

Table~\ref{tab:supp_egowalk_inference_time} provides a stage-wise breakdown of the computational costs, and Fig.~\ref{fig:supp_egowalk_inference_time_composition} visualizes the inference-time composition and total latency, complementing the overall inference latency comparison in the main paper. For NoMaD, diffusion sampling accounts for most of the measured inference time. NWM-S is dominated by repeated diffusion-based visual generation, whereas RAE-NWM spends most of its computation on latent ODE solving. In contrast, our method concentrates its computation in the eight-step autoregressive latent rollout, with relatively small overhead from visual encoding and future-aligned waypoint decoding. These results highlight the computational differences between iterative planning-based approaches and our direct waypoint generation framework.

\noindent\textbf{Planning Configuration of World-Model Baselines.} We adopt the planning configurations provided in the original implementations of NWM-S and RAE-NWM. Both NWM-S and RAE-NWM employ Cross-Entropy Method (CEM) planning with 120 candidate trajectories, an eight-step prediction horizon, and one optimization iteration. NWM-S evaluates each candidate three times using LPIPS (AlexNet) between the predicted final image and the goal image, averages the scores, and selects the top five candidates. RAE-NWM evaluates each candidate once using the cosine distance between the predicted final DINOv2 representation and the goal representation, retaining the top three candidates. Both methods aggregate the selected candidates and perform a final rollout. Additionally, NWM-S uses 250 diffusion sampling steps, whereas RAE-NWM employs 50 Euler steps for latent ODE integration.

%% file: supplementary/tables/table_s5.tex
\begin{table}[!htbp]
  \centering
  \renewcommand{\thetable}{S\arabic{table}}
  \caption{\textbf{Module-level inference-time breakdown on EgoWalk.}
  ``Other'' accounts for the difference between total latency and the sum of individual stages.}
  \label{tab:supp_egowalk_inference_time}
  \small
  \setlength{\tabcolsep}{3pt}
  \begin{tabular}{@{}llr@{}}
    \toprule
    Method  & Computational Stage              & Time          \\
    \midrule
    NoMaD   & Visual conditioning               & 6.100992\,ms \\
            & Diffusion sampling                & 17.974527\,ms \\
            & Waypoint decoding                 & 0.056320\,ms \\
            & Other & 0.021297\,ms \\
            & Total                             & 24.153136\,ms \\
    \midrule
    NWM-S   & VAE encoding                      & 46.728277\,s  \\
            & Diffusion sampling                & 398.712258\,s \\
            & VAE image decoding                & 24.615302\,s  \\
            & Other & 0.225704\,s   \\
            & Total                             & 470.281542\,s \\
    \midrule
    RAE-NWM & Representation encoding           & 0.278836\,s   \\
            & Latent ODE solve                  & 156.391590\,s \\
            & Other & 0.037369\,s   \\
            & Total                             & 156.707795\,s \\
    \midrule
    FAWN (Ours) & Visual encoding                   & 0.873280\,ms \\
            & Autoregressive latent rollout     & 8.115200\,ms \\
            & Future-aligned waypoint decoding  & 0.051200\,ms \\
            & Other & 0.033861\,ms \\
            & Total                             & 9.073541\,ms \\
    \bottomrule
  \end{tabular}
\end{table}

%% file: supplementary/sections/D.tex
\section{Zero-Shot Simulation in Habitat}
\begin{figure*}[!t]
  \centering
  \includegraphics[width=\textwidth]{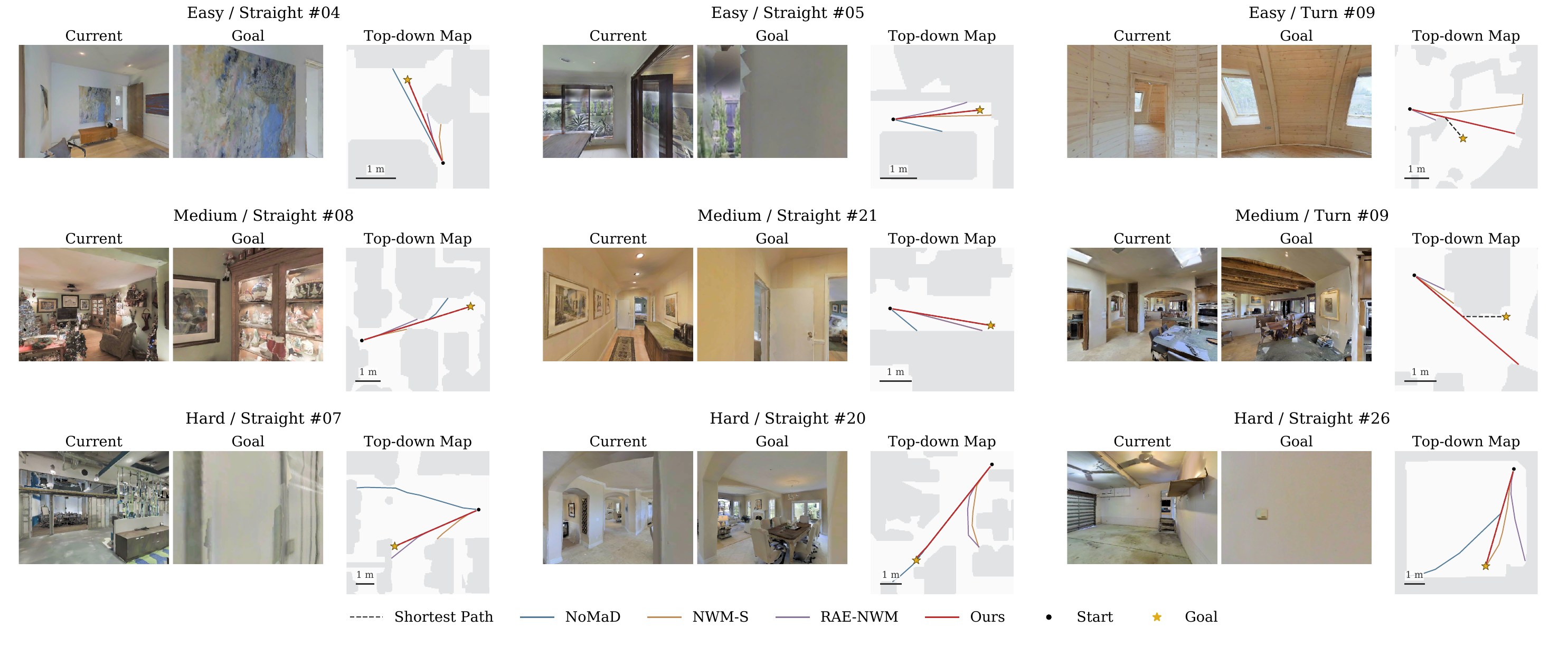}
  \captionsetup{skip=5pt}
  \caption{\textbf{Qualitative comparison of zero-shot closed-loop navigation on MP3D.} Nine representative episodes are shown, each containing the current observation, goal image, and a top-down map of the executed trajectories. We compare NoMaD, NWM-S, RAE-NWM, and our method, together with the reference shortest path. The start and goal locations are indicated by a black dot and a yellow star, respectively.}
  \label{fig:mp3d_qualitative_topdown_supp}
\end{figure*}

\noindent\textbf{MP3D Benchmark Construction.} We evaluate closed-loop navigation on 150 fixed episodes sampled from 90 MP3D scenes. Episodes are categorized by navmesh geodesic distance into easy (\(1.5\leq d_{\mathrm{geo}}<3\) m), medium (\(3\leq d_{\mathrm{geo}}<5\) m), and hard (\(5\leq d_{\mathrm{geo}}\leq10\) m), with 50 episodes per category. Each difficulty level contains 35 near-straight and 15 turning routes, for a total of 105 near-straight and 45 turning episodes. The evaluation episodes were selected and fixed before running any model evaluations, without considering model performance.

Route categories are determined from the navigable shortest path. We simplify each path using the Ramer--Douglas--Peucker algorithm with a tolerance of 0.10 m and discard segments shorter than 0.05 m. Classification considers the geodesic-to-Euclidean distance ratio, significant heading changes, maximum turning angle, initial goal bearing, and the difference between initial and final path headings.

\begin{figure*}[!t]
  \centering
  \includegraphics[width=\linewidth]{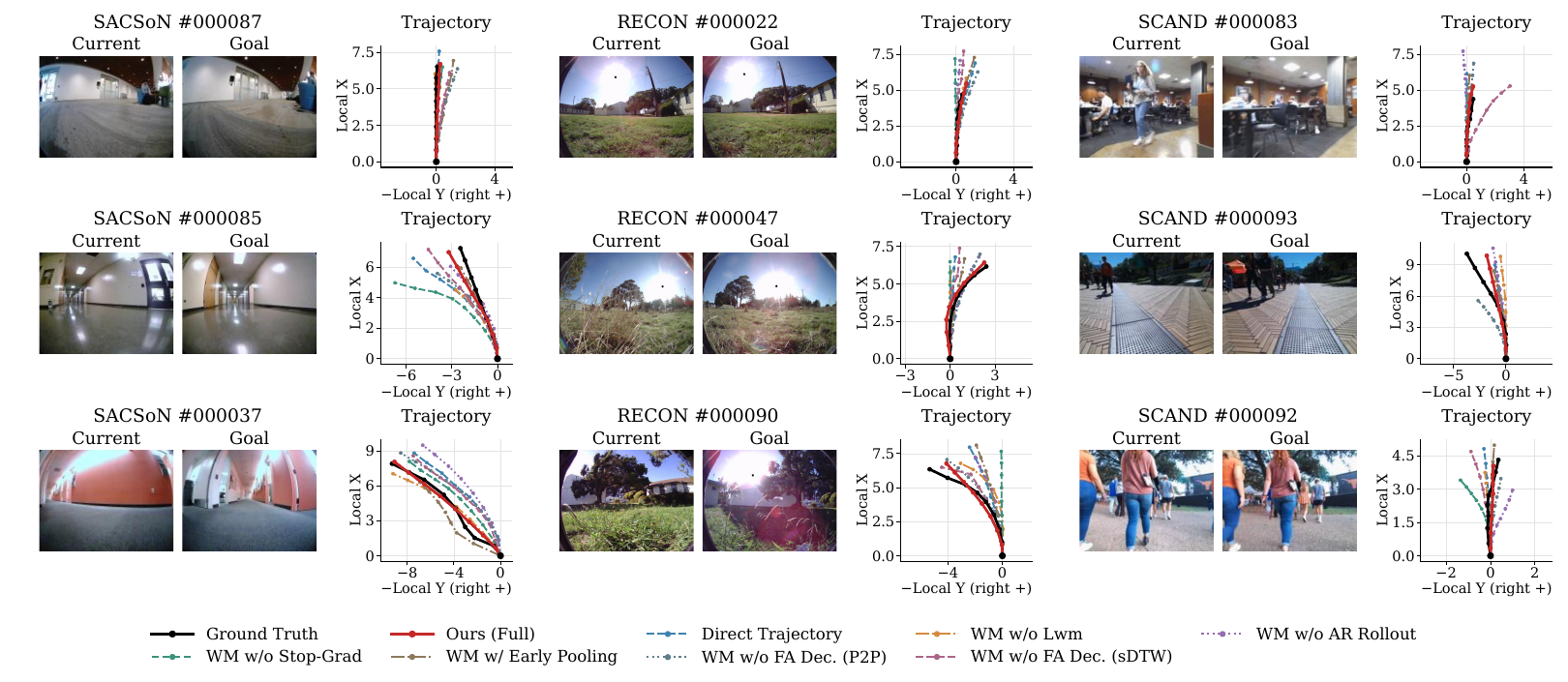}
  \captionsetup{skip=5pt}
  \caption{\textbf{Qualitative trajectory comparison for the ablation study.} For examples from SACSoN, RECON, and SCAND, we compare trajectories predicted by the full model and seven ablation variants with the ground truth.}
  \label{fig:supp_qualitative_ablation_trajectories}
\end{figure*}

Episode start and goal positions are sampled from navigable locations with a minimum endpoint obstacle clearance of 0.15 m. Start and goal orientations follow the first and final segments of the simplified path, respectively. The goal RGB image is rendered once at the designated goal pose and remains fixed throughout the episode. The simulator uses a camera resolution of \(640\times480\), a horizontal field of view of \(90^\circ\), and a camera height of 1.5 m.

\noindent\textbf{Closed-Loop Control Protocol.} For NWM-S, since the original planning configuration is highly time-consuming, we adopt the accelerated CEM planning configuration of UA-NWM (arXiv:2608.05597), using 32 candidate trajectories per iteration and three optimization iterations. For RAE-NWM, we retain its original CEM planning configuration with 120 candidate trajectories and one optimization iteration. All methods, including FAWN, use the same waypoint-following controller commonly adopted in Habitat, which converts the target waypoint into discrete turn and forward actions, so that performance differences arise only from the predicted waypoints. At each replanning step, the model predicts eight local waypoints. Following NoMaD, the third waypoint is selected as the control target. Predicted normalized coordinates are converted to meters using a scale factor of 0.25 m.
After each control update, a new RGB observation is incorporated into the four-frame observation history and the model predicts a new waypoint sequence. Each episode allows at most 40 control updates and terminates when the agent reaches within 0.2 m of the goal or exhausts the budget. Success at a given distance threshold is determined by whether the agent reaches that threshold at any evaluated state during the episode.

Figure~\ref{fig:mp3d_qualitative_topdown_supp} presents qualitative comparisons of executed navigation trajectories across representative MP3D episodes.

%% file: supplementary/sections/E.tex
\section{Ablation Studies}
\noindent\textbf{Ablation Analysis.} All ablation variants are trained for 20 epochs using the same dataset splits, sampling protocol, and optimization settings, except for their respective architectural or objective modifications. For each variant, we independently select the validation-best checkpoint following the same fixed validation protocol described in Section~\ref{sec:supp_in_domain}. The selected checkpoints (zero-based epochs) are: Full (18), Direct Trajectory (11), w/o \(\cL_{\mathrm{wm}}\) (18), w/o AR Rollout (14), w/o Stop-Grad (14), Early Pooling (10), w/o FA Dec. (P2P) (11), and w/o FA Dec. (sDTW) (18). Offline trajectory prediction is evaluated on the original benchmark (\(\dagger\)), using the same fixed evaluation entries and ATE/RPE computation across all variants. Closed-loop navigation is evaluated on the same 150 MP3D episodes under identical settings. Figure~\ref{fig:supp_qualitative_ablation_trajectories} presents qualitative trajectory comparisons on SACSoN, RECON, and SCAND.

%% file: supplementary/sections/F.tex
\makeatletter
\setlength{\@dblfptop}{0pt}
\setlength{\@dblfpsep}{\dblfloatsep}
\makeatother

\section{Hyperparameter Sensitivity Analysis}
\input{\suppdir tables/table_s6}

\input{\suppdir tables/table_s7}

\noindent\textbf{Experimental Setup.} We investigate the sensitivity of FAWN to the world-model loss weight \(\lambda_{\mathrm{wm}}\) and the peak learning rate. All experiments use the same training, validation, and test splits as in the main paper. Each hyperparameter is varied independently while keeping the remaining training settings fixed. All configurations follow the same validation-based checkpoint selection protocol and are evaluated on in-domain trajectory prediction on SACSoN, RECON, and SCAND under the original benchmark (\(\dagger\)), zero-shot cross-dataset generalization on EgoWalk, and zero-shot closed-loop navigation on MP3D. The default setting (\(\lambda_{\mathrm{wm}}=1.0\) and a peak learning rate of \(2.5\times10^{-5}\)) is selected based on validation performance.

\noindent\textbf{World-Model Loss Weight.} We evaluate four values of \(\lambda_{\mathrm{wm}}\): 0.5, 1.0, 2.0, and 3.0. As shown in Table~\ref{tab:supp_lambda_wm_sensitivity}, performance exhibits relatively modest fluctuations when \(\lambda_{\mathrm{wm}}\) ranges from 0.5 to 2.0, while setting \(\lambda_{\mathrm{wm}}\) to 3.0 generally leads to less favorable results.

\noindent\textbf{Learning Rate.} We evaluate four peak learning rates: \(1.0\times10^{-5}\), \(2.5\times10^{-5}\), \(3.5\times10^{-5}\), and \(5.0\times10^{-5}\). The model exhibits some sensitivity to the learning rate, with different learning rates yielding varying performance across evaluation datasets and tasks, as shown in Table~\ref{tab:supp_lr_sensitivity}.

%% file: supplementary/tables/table_s6.tex
\begin{table*}[!t]
  \centering
  \renewcommand{\thetable}{S\arabic{table}}
  \caption{\textbf{Sensitivity to the world-model loss weight (\(\lambda_{\mathrm{wm}}\)).} We evaluate its impact on in-domain trajectory prediction (SACSoN, RECON, and SCAND)\(^{\dagger}\), zero-shot cross-dataset generalization (EgoWalk), and closed-loop navigation (MP3D).}
  \label{tab:supp_lambda_wm_sensitivity}
  \small
  \setlength{\tabcolsep}{4pt}
  \begin{tabular*}{\linewidth}{@{\extracolsep{\fill}}lcccccc!{\vrule width 1pt}cccccc@{}}
    \toprule
    \multirow{2}{*}{\(\lambda_{\mathrm{wm}}\)}
    & \multicolumn{2}{c}{\textbf{SACSoN}}
    & \multicolumn{2}{c}{\textbf{RECON}}
    & \multicolumn{2}{c}{\textbf{SCAND}}
    & \multicolumn{4}{c}{\textbf{EgoWalk}}
    & \multicolumn{2}{c}{\textbf{MP3D}} \\
    \cmidrule(lr){2-3}\cmidrule(lr){4-5}\cmidrule(lr){6-7}\cmidrule(lr){8-11}\cmidrule(lr){12-13}
    & \textbf{ATE}\(\downarrow\) & \textbf{RPE}\(\downarrow\)
    & \textbf{ATE}\(\downarrow\) & \textbf{RPE}\(\downarrow\)
    & \textbf{ATE}\(\downarrow\) & \multicolumn{1}{c}{\textbf{RPE}\(\downarrow\)}
    & \textbf{DTW}\(\downarrow\) & \textbf{FDE}\(\downarrow\) & \textbf{ATE}\(\downarrow\) & \textbf{RPE}\(\downarrow\)
    & \textbf{SR@1m}\(\uparrow\) & \textbf{SR@0.2m}\(\uparrow\) \\
    \midrule
    0.5        & 1.634          & 0.556          & 1.176          & 0.345          & \textbf{2.205} & \textbf{0.511} & \textbf{7.784} & \textbf{4.633} & \textbf{2.993} & \textbf{0.797} & 60.00          & 40.67          \\
    1.0 (Ours) & \textbf{1.606} & \textbf{0.542} & \textbf{1.096} & \textbf{0.315} & 2.246          & 0.517          & 8.198          & 4.844          & 3.111          & 0.824          & \textbf{66.67} & 49.33          \\
    2.0        & 1.651          & 0.549          & 1.105          & \textbf{0.315} & 2.387          & 0.538          & 7.891          & 4.694          & 3.011          & 0.803          & 63.33          & \textbf{50.67} \\
    3.0        & 1.619          & 0.551          & 1.143          & 0.321          & 2.427          & 0.540          & 8.150          & 4.853          & 3.112          & 0.823          & 61.33          & 37.33          \\
    \bottomrule
  \end{tabular*}
\end{table*}

%% file: supplementary/tables/table_s7.tex
\begin{table*}[!t]
  \centering
  \renewcommand{\thetable}{S\arabic{table}}
  \caption{\textbf{Sensitivity to the peak learning rate.} We examine its influence on in-domain trajectory prediction (SACSoN, RECON, and SCAND)\(^{\dagger}\), zero-shot cross-dataset generalization (EgoWalk), and closed-loop navigation (MP3D).}
  \label{tab:supp_lr_sensitivity}
  \small
  \setlength{\tabcolsep}{4pt}
  \begin{tabular*}{\linewidth}{@{\extracolsep{\fill}}lcccccc!{\vrule width 1pt}cccccc@{}}
    \toprule
    \multirow{2}{*}{Learning Rate}
    & \multicolumn{2}{c}{\textbf{SACSoN}}
    & \multicolumn{2}{c}{\textbf{RECON}}
    & \multicolumn{2}{c}{\textbf{SCAND}}
    & \multicolumn{4}{c}{\textbf{EgoWalk}}
    & \multicolumn{2}{c}{\textbf{MP3D}} \\
    \cmidrule(lr){2-3}\cmidrule(lr){4-5}\cmidrule(lr){6-7}\cmidrule(lr){8-11}\cmidrule(lr){12-13}
    & \textbf{ATE}\(\downarrow\) & \textbf{RPE}\(\downarrow\)
    & \textbf{ATE}\(\downarrow\) & \textbf{RPE}\(\downarrow\)
    & \textbf{ATE}\(\downarrow\) & \multicolumn{1}{c}{\textbf{RPE}\(\downarrow\)}
    & \textbf{DTW}\(\downarrow\) & \textbf{FDE}\(\downarrow\) & \textbf{ATE}\(\downarrow\) & \textbf{RPE}\(\downarrow\)
    & \textbf{SR@1m}\(\uparrow\) & \textbf{SR@0.2m}\(\uparrow\) \\
    \midrule
    \(1.0\times10^{-5}\)        & 1.772          & 0.603          & 1.868          & 0.524          & 2.417          & 0.559          & 8.062          & 4.801          & 3.077          & 0.824          & 65.33          & 45.33          \\
    \(2.5\times10^{-5}\) (Ours) & \textbf{1.606} & \textbf{0.542} & \textbf{1.096} & 0.315          & \textbf{2.246} & 0.517          & 8.198          & 4.844          & 3.111          & 0.824          & \textbf{66.67} & \textbf{49.33} \\
    \(3.5\times10^{-5}\)        & 1.700          & 0.555          & 1.147          & 0.325          & 2.297          & 0.517          & 8.443          & 5.029          & 3.188          & 0.863          & 58.67          & 36.67          \\
    \(5.0\times10^{-5}\)        & 1.620          & 0.557          & 1.121          & \textbf{0.309} & 2.341          & \textbf{0.513} & \textbf{7.991} & \textbf{4.767} & \textbf{3.063} & \textbf{0.810} & 62.67          & 46.67          \\
    \bottomrule
  \end{tabular*}
\end{table*}